\documentclass[preprint,12pt]{elsarticle}

\usepackage{amsmath, amssymb, amsthm}
\usepackage{mathtools}
\usepackage{graphicx}
\usepackage{booktabs}
\usepackage{nicematrix}
\usepackage[margin=1in]{geometry}
\usepackage{xcolor}
\usepackage{microtype}
\usepackage{hyperref}
\usepackage{cleveref}
\usepackage{subcaption}

\newtheorem{theorem}{Theorem}
\newtheorem{corollary}[theorem]{Corollary}

\newtheorem{proposition}[theorem]{Proposition}

\newcommand{\supp}{\mathrm{supp}}
\newcommand{\EDAN}{E_{\mathrm{DAN}}}

\begin{document}

\begin{frontmatter}

\title{Retrieving the Union of Tied Memories: \\From Binary Rules to Bistable Networks and Analog Circuits}

\author[iu-phys,iu-cogsci]{Ryan C. Cerauli}
\author[iu-phys]{Paul M. Eugenio}
\author[iu-cogsci]{Anthony F. Beavers}

\address[iu-phys]{Department of Physics, Indiana University
  Bloomington, 727 E.\ 3rd St., Bloomington, IN 47405, USA}
\address[iu-cogsci]{Cognitive Science Program, Indiana University
  Bloomington, 1001 E.\ 10th St., Bloomington, IN 47405, USA}

\begin{abstract}

When a cue matches several stored memories equally well, a content-addressable memory must either choose among them or keep them all. We use these ties as a probe of retrieval dynamics, comparing how (i) binary, (ii) continuous, and (iii) analog memories preserve or break the symmetry between tied winners. A tie-preserving binary rule produces the union of the tied memories, which is the set of completions consistent with the cue; and for partial cues supports an exact feature-wise search over all memories. 

In contrast, continuous modern Hopfield type memories exhibit a stationary point at the mean of tied memories, which we find are {\it unstable} for large $\beta$. We show that a gate-like feature activation (with threshold $y$) stabilizes the union, and we determine its stability condition from the curvature of the energy. Additionally, we find that a second boundary, where non-winning memories turn on, is a fold ({\small{a.k.a}} saddle-node) bifurcation with bistability, hysteresis, and a cusp. We provide the phase diagram in ($\beta,y$).

Finally, we model a single-pass analog implementation, a subthreshold winner-take-all feeding a threshold gate. We find it shares the Hopfield networks failure modes---but lacks both the feedback driven instability \& hysteresis. Device mismatch, measured against the voltage step per count, sets a precision floor that no choice of threshold removes.


\end{abstract}


\end{frontmatter}

\section{Introduction}
\label{sec:intro}

Content-addressable memories (CAMs) retrieve stored data by content rather than by an address \cite{Pagiamtzis2006}, and are used wherever a search over many entries must be done in parallel. In practice, many applications only require a closest (rather than exact) match, and so the memory needs to rank its entries by how similar they are to the cue \& return the best \cite{Mattausch2002}. In the case of multiple equal matches, the memory needs to either select a single winner or return them all. This requires a selection mechanism. For best-match CAMs \& Hamming nets this means a winner-take-all (WTA), or a digital tournament tree \cite{Knuth1998}---which select a single winner \cite{Lippmann1987}.

\begin{figure}[t]
  \centering
  \includegraphics[width=0.7\linewidth]{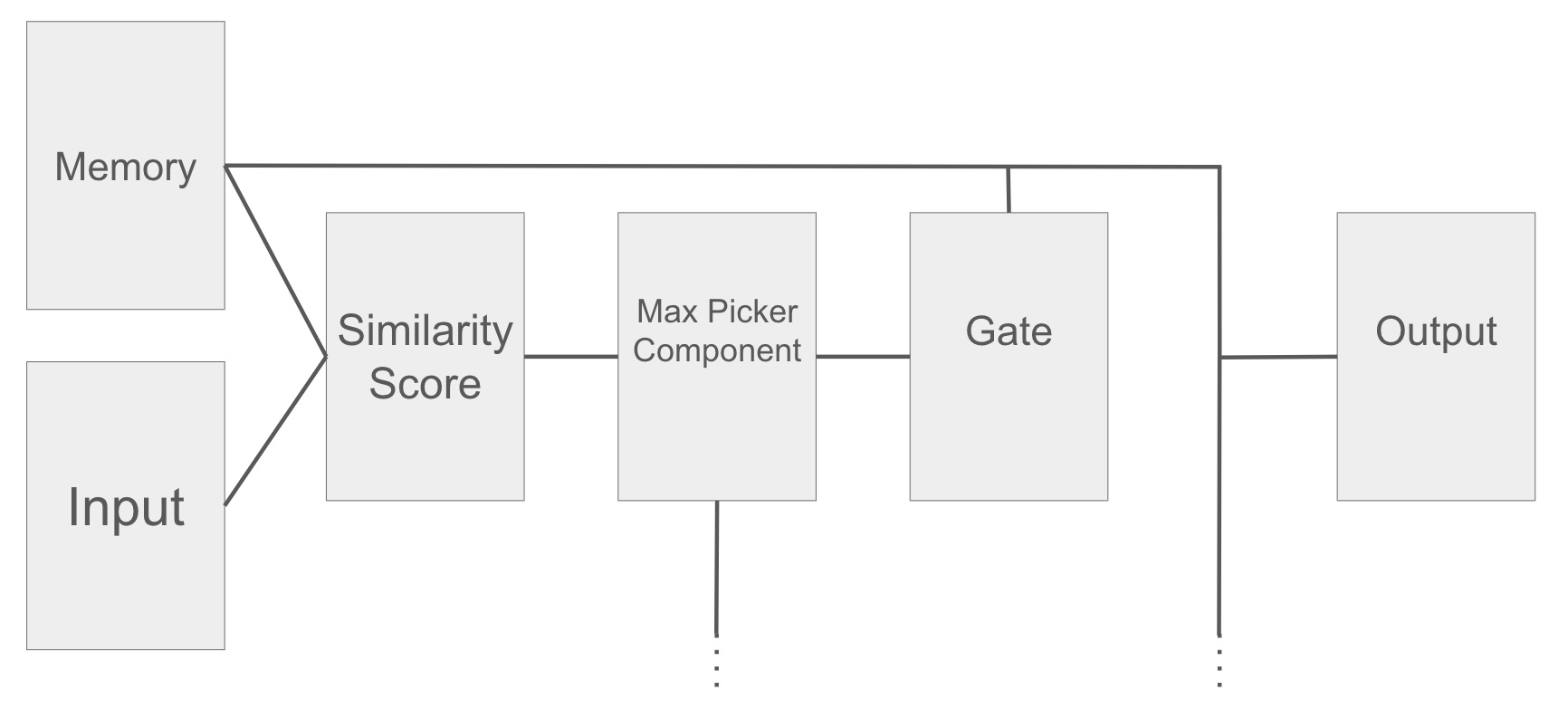}
  \caption{Schematic of gated feedforward network}
  \label{fig:circuit}
\end{figure}

Returning all tied winners instead preserves the ambiguity of the cue. As a binary rule this means keeping all winners \& returning their union, i.e the feature-wise OR of the tied memories. For partial cues on one-hot codes, this ambiguity can be exploited to perform an exact feature-wise search over all stored memories \cite{Ullmann2007,Lecoutre2011}. Implementationally, whether a given memory preserves such ties, or breaks them in favour of a single winner, depends on its selection mechanism. In binary \& circuit memories the selection mechanism is a separate stage after the similarity (Fig \ref{fig:circuit}): a digital maximum search keeps every tie \cite{Falkoff1962}, a priority rule or tournament keeps one \cite{Knuth1998}, and an analog WTA shares its current equally among exactly tied inputs \cite{Lazzaro1989, Elfadel1993} (though device offsets can break the tie).

However, in continuous memories, such as the modern Hopfield networks (MHNs), there is no separate stage. In such networks, the selection is a fixed point of the flow driven by similarity \cite{Ramsauer2021}. Whether such a flow preserves a tie is therefore a question of its dynamics \cite{SchimmentiCiarchi2026}. For MHNs the tied winners share the softmax weight, and the retrieved state sits at their mean. While the mean is a stationary point, it is unstable toward a single winner for large $\beta$ \cite{SchimmentiCiarchi2026}. Perturbations away from the mean pick up activation on features private to a single winner (i.e not a shared feature). This biases the flow toward a single memory, and the perturbation grows. We add a gate-like activation, with threshold $y$, to the feature layer of the two-layer formulation of Ref \cite{KrotovHopfield2021}, so that each feature is gated after the readout \& before the next similarity. We find that this gate stabilizes the union by desensitizing the non-shared features to shifts in weight, \& thus cutting the feedback. 

For fixed $\beta$, the above transition from unstable to stable ties occurs with decreasing $y$. However, if $y$ is too small a non-winning memory can leak in. The winners stay tied, but the output gains the non-winner's (a distractor's) features. A memory that shares features with the winners receives a small softmax weight, which the gate amplifies by turning on its private (not shared with winners) features, raising its similarity \& hence its weight. This leak sets in through a fold (a.k.a saddle-node) bifurcation, with bistability \& hysteresis in $y$ that vanish at a cusp. The union is thus retrieved in a window of $y$, bounded by the two transitions, which together give the phase diagram in $(\beta, y)$.

Finally, we model a single-pass analog implementation, a WTA built from CMOS transistors operating below threshold, feeding a threshold gate. Since subthreshold current is exponential in gate voltage, the WTA computes the same softmax as the MHN's memory layer \cite{Elfadel1993}, and the gate plays the role of the feature activation, so the circuit is the softmax \& gate without the feedback loop. This raises the question of whether continuous MHNs \& gated analog circuits share failure modes. Note that in practice, no two transistors are identical: fabrication leaves each branch of the WTA with a small, random, but fixed shift in its effective input (an input-referred offset) which is roughly Gaussian \& set once per chip \cite{Kinget2005}. 

We find that, with offsets, the circuit has two failure modes. A near-miss memory, one count below the winners, can pass the gate, \& a tied winner can be pushed below it. Notice that these are the static counterparts of the leak \& the collapse of the gated network: what feedback grows in the network, a fixed offset produces in a single pass. Without feedback, however, there is neither a symmetry-breaking instability nor hysteresis. This informs us that the instability \& hysteresis are properties of the loop; while the precision floor (set by offsets), is a property of the softmax \& gate themselves. To demonstrate this, we computed a phase diagram in $(\lambda,\beta_{\text{eff}})$ for hard threshold $\lambda$ \& effective inverse softmax temperature $\beta_{\text{eff}}$. Rather than checking tie stability (as for Fig \ref{fig:phase-e1}), we pass a partial cue, and ask if an exact union is selected (Fig \ref{fig:wta-circuit}). When we compare this against the same test performed with the gated MHN (Fig \ref{fig:e1-window}), assuming same offsets, we find the validity window tracks the same boundaries as the circuit. The exception is the upper boundary, which for the gated MHN lies at smaller $y$, due to the feedback-driven single-winner instability.
 

\section{Dynamic Associative Networks}
\label{sec:dan}

We employ the {\it Dynamic Associative Network} (DAN), a binary associative memory in the family of the Steinbuch--Willshaw nets \cite{Steinbuch1961, Willshaw1969}. The DAN was introduced by Beavers as a research \& educational tool, implemented as local circuit logic coded in spreadsheets \cite{DANTypicality, DANTeleo, CompDAN}---and it exhibits the union-of-tied-winners rule which is the focus of this manuscript.\footnote{We specifically explore the DAN Core CAM architecture, which is a subclass of the larger DAN class. More sophisticated models are currently being studied. For the remainder of the paper we will denote this specific architecture as DAN in place of DAN Core CAM.} Here we formalize its rules algebraically; and we provide additional proofs \& discuss the geometry of its latent space in the Appendix.

\subsection{Encoding}
\label{sec:encoding}

We take a dataset $C$ that consists of $m$ items, each described by $r$
categorical features, where feature $i$ takes one of $t_i$ distinct values.
Each categorical feature is assigned its own block of $t_i$ binary
coordinates, and a value is encoded as a one-hot vector in that block. We
encode an item by concatenating its $r$ blocks:
\begin{equation}
  \mathbf{d} = \mathbf{v}_1 \oplus \cdots \oplus \mathbf{v}_r
  \in \{0,1\}^n, \qquad n = \sum_{i=1}^r t_i ,
  \label{eq:encoding}
\end{equation}
where each $\mathbf{v}_i \in \{0,1\}^{t_i}$ has exactly one nonzero entry.
We call the blocks \emph{subspaces} and denote $\Theta$ as the encoding map.
Every encoded item has $|\supp(\mathbf{d})| = r$. Thus, the set of all such
vectors,
\begin{equation}
\begin{split}
  \mathcal{M} &\equiv \{\mathbf{d} \in \{0,1\}^n :
                \text{one 1 per subspace}\}, \\
  |\mathcal{M}| &= \textstyle\prod_{i=1}^r t_i ,
\end{split}
\label{eq:validset}
\end{equation}
is the set of \emph{valid memories}. The DAN stores the $m$ encoded items
$\mathbf{d}_j = \Theta(\mathbf{c}_j)$ as the rows of a binary matrix
$\mathbf{D} = \Theta(C) \in \{0,1\}^{m \times n}$.

For example, the dataset
$C^* = \{(\text{red, circle}), (\text{blue, circle}), (\text{green, square}),
(\text{yellow, square})\}$
has $r=2$, $t_1 = 4$, $t_2 = 2$, $n=6$, and is encoded as
\begin{equation}
\mathbf{D}^* = \Theta(C^*) =
\begin{pNiceMatrix}[first-row]
  \text{red} & \text{blue} & \text{green} & \text{yellow} & \text{circle} & \text{square} \\
  1 & 0 & 0 & 0 & 1 & 0 \\
  0 & 1 & 0 & 0 & 1 & 0 \\
  0 & 0 & 1 & 0 & 0 & 1 \\
  0 & 0 & 0 & 1 & 0 & 1
\end{pNiceMatrix}.
\label{eq:Dexample}
\end{equation}

\paragraph{Similarity}
Because all vectors are binary, for any memory $\mathbf{d}$ and any binary
vector $\mathbf{x}$,
\begin{equation}
  \mathbf{d} \cdot \mathbf{x} = |\supp(\mathbf{d}) \cap \supp(\mathbf{x})| .
  \label{eq:overlap}
\end{equation}
When $\mathbf{x} \in \mathcal{M}$, this counts the subspaces on which
$\mathbf{d}$ and $\mathbf{x}$ agree. Hence $\mathbf{d}\cdot\mathbf{x} = r$
iff $\mathbf{d} = \mathbf{x}$, and
\begin{equation}
  \rho(\mathbf{d},\mathbf{x}) \equiv r - \mathbf{d}\cdot\mathbf{x}
  \label{eq:rho}
\end{equation}
is the number of subspaces in which they differ. This is the Hamming distance
between the underlying categorical items, i.e.\ the $q$-ary Hamming distance
on $r$-tuples \cite{MacWilliamsSloane1977}; the binary Hamming distance
between the encodings is $2\rho$.


\paragraph{Defects}
When every feature takes the same number of values, $t_i = t$, the space $\mathcal{M}$ has a simple geometry. Relabelling values within a subspace preserves $\rho$, so we may take any reference memory (or the query) to have its first value active in every subspace, i.e one-hot ${\bf e}_1 = (1,0,0,\cdots)$. We then read the $r$ subspaces as sites of a lattice, with ${\bf e}_1$ the vacuum, or empty site. A memory with ${\bf e}_k$, $k \neq 1$, at site $i$ has a {\it defect} there, \& $k$ is its {\it flavour}. Any valid memory then differs from the reference by $u = \rho$ defects. The shell \& ball sizes are the $q$-ary Hamming volumes \cite{MacWilliamsSloane1977, KrivelevichSudakovVu2003}
\begin{equation}
  S_u = \underbrace{\binom{r}{u}}_{\text{which sites}}
        \underbrace{(t-1)^u}_{\text{which flavours}},
  \qquad |B_b| = \sum_{u=0}^{b} S_u .
  \label{eq:defect-count}
\end{equation}
Notice that a twisted translation $g$, which shifts every site by one \& advances the flavour at one site, preserves $u$ (\cref{app:defects}).\footnote{$g$ is the constacyclic shift of coding theory \cite{Berlekamp1968}, \& an element of $S_{t-1} \wr C_r$ with cycle product of order $t-1$ \cite{JamesKerber1981}.} Almost all of its orbits have length $L = r(t-1)$, in every shell, independent of $u$. This informs us that each shell is a stack of $S_u/L$ rings of equal circumference, and thus $\mathcal{M}$ has a cylindrical geometry about any reference.

\subsection{Retrieval}
\label{sec:retrieval}

A query is any binary vector $\mathbf{i} \in \{0,1\}^n$. Typically
$\mathbf{i}$ encodes an item with some features unknown (those subspaces
left at zero), but general binary inputs are allowed so that outputs can be
fed back in. Retrieval has three steps:
\begin{align}
  \mathbf{o} &= \mathbf{D}\,\mathbf{i},
  \label{eq:odef} \\
  f_k &= \max_j \; o_j\, D_{jk},
  \label{eq:max_rule} \\
  \mathcal{D}(\mathbf{i}) &= \mu(\mathbf{f}), \qquad
  \mu_k(\mathbf{f}) =
  \begin{cases}
    1 & f_k = \max_l f_l > 0, \\
    0 & \text{otherwise.}
  \end{cases}
  \label{eq:mu}
\end{align}
By \eqref{eq:overlap}, $o_j$ is the number of subspaces on which memory $j$
agrees with the query. \Cref{eq:max_rule} weights each row by its
similarity score $o_j$ and gives each coordinate $k$ the best score among
memories active at $k$. \Cref{eq:mu} thresholds
exactly the coordinates that attain the global best score. If instead we were to introduce a rule that keeps a single winner, the scheme would reduce to a Hamming network \cite{Lippmann1987}. We study the case where we keep all tied winners.

\subsection{Fixed points}
\label{sec:fixedpoint}

Write $o^\star = \max_j o_j$ for the best overlap with a query $\mathbf{i}$,
\begin{equation}
  W \equiv \{\, j : o_j = o^\star \,\}, \qquad N \equiv |W|,
  \label{eq:Wdef}
\end{equation}
for the indices of the memories that attain it, and $\mathbf{1}_S$ for the
indicator vector of a coordinate set $S$.

\begin{theorem}[Retrieval rule]
\label{thm:fixedpoint}
Let $\mathbf{i} \in \{0,1\}^n$ be a query with $o^\star > 0$. Then
\begin{equation}
  \mathcal{D}(\mathbf{i}) = \mathbf{1}_S, \qquad
  S \equiv \bigcup_{j \in W} \supp(\mathbf{d}_j),
  \label{eq:fixedpoint}
\end{equation}
and $\mathcal{D}(\mathbf{1}_S) = \mathbf{1}_S$.
\end{theorem}

\begin{proof}
By \eqref{eq:max_rule}, $f_k = \max\{o_j : k \in \supp(\mathbf{d}_j)\}$, or
$0$ if no memory is active at $k$. So $\max_l f_l = o^\star$, and
$f_k = o^\star$ exactly when some memory in $W$ is active at $k$, i.e.\ when
$k \in S$. Thresholding by $\mu$ gives \eqref{eq:fixedpoint}.

For stability, query with $\mathbf{1}_S$. Every $j \in W$ has
$\supp(\mathbf{d}_j) \subseteq S$, so $\mathbf{d}_j \cdot \mathbf{1}_S = r$
by \eqref{eq:overlap}, the largest value any memory can attain. The winners
for $\mathbf{1}_S$ are therefore
$W' = \{\, j : \supp(\mathbf{d}_j) \subseteq S \,\} \supseteq W$, and the
union of their supports is again $S$.
\end{proof}

A query with $o^\star = 0$ returns $\mathbf{0}$, which is itself fixed, so:

\begin{corollary}[One-step convergence]
\label{cor:convergence}
$\mathcal{D}(\mathcal{D}(\mathbf{i})) = \mathcal{D}(\mathbf{i})$ for every
$\mathbf{i} \in \{0,1\}^n$.
\end{corollary}

When the best match is unique ($N = 1$) the output is that memory. When
$N > 1$ it is the union of the tied memories. In each subspace the union
activates every value held by some winner, so it generally lies outside
$\mathcal{M}$: it is a per-subspace superposition of the tied memories. Two features of this state are used below. First, the
winner set of the fixed point, $W'$, can be larger than $W$: any stored
memory whose value in every subspace is held by some winner scores $r$ on
$\mathbf{1}_S$. For example, if $A = (a_1, a_2)$ and $B = (b_1, b_2)$ tie,
a stored $C = (a_1, b_2)$ joins them. Second, the union is reached and held
without iteration; whether a continuous network can do the same is the
question of \cref{sec:e1}. \Cref{sec:union} develops what the union represents.

\paragraph{Energy}
Define
\begin{equation}
  \EDAN(\mathbf{i}) \equiv -\max_j \, \mathbf{d}_j \cdot \mathbf{i}
  = -o^\star .
  \label{eq:edan}
\end{equation}
For $\mathbf{x} \in \mathcal{M}$ this is
$\min_j \rho(\mathbf{d}_j, \mathbf{x}) - r$, the distance to the nearest
stored memory up to a constant. Retrieval selects the memories of lowest
energy by construction, and since $\EDAN(\mathcal{D}(\mathbf{i})) = -r \le
\EDAN(\mathbf{i})$ whenever $o^\star > 0$, the minimum is reached in one
step.

\section{What the union computes}
\label{sec:union}

A tie is usually treated as a failure of nearest-neighbour retrieval. This is because the
cue does not determine a memory, and the network must either pick one or
return a mixture (a.k.a "crosstalk"). For the DAN the tie has a definite meaning. This section
shows that the union output is the exact set of completions the stored data
allows, that it carries a second measure of distance alongside the overlap,
and that it supports an exact search by feedback.

\subsection{Conditional support}
\label{sec:condsupport}

Note that a query ${\bf i}$ does not have to be assigned finite support in each of its subspaces, i.e $\supp({\bf i})<r$. We refer to such a case as a "partial cues", and write it as a set of coordinates $Q$, at most one per subspace, so
that $\mathbf{i} = \mathbf{1}_Q$ and $o_j = |Q \cap \supp(\mathbf{d}_j)|$.
Call $Q$ \emph{consistent} if some stored memory contains it.

\begin{proposition}[Conditional support]
\label{prop:condsupport}
If $Q$ is consistent, then $W = \{\, j : Q \subseteq \supp(\mathbf{d}_j)\,\}$
and, in every subspace $i$, the output activates exactly the values that
co-occur with all of $Q$ in some stored memory:
\begin{equation}
  S_i \equiv S \cap \text{(subspace } i)
  = \{\, k \in \text{subspace } i :
         \exists j,\ Q \cup \{k\} \subseteq \supp(\mathbf{d}_j) \,\}.
  \label{eq:condsupport}
\end{equation}
\end{proposition}

\begin{proof}
$o_j \le |Q|$, with equality iff $Q \subseteq \supp(\mathbf{d}_j)$; since $Q$
is consistent the maximum is $|Q|$. \Cref{thm:fixedpoint} gives the rest.
\end{proof}

For a single-feature cue, $Q = \{k\}$, this is the set of values that ever
co-occur with $k$. For larger cues it is the analogue of a database
selection: every value, in every unspecified subspace, of every stored record
that matches the cue. If $Q$ is inconsistent, the winners are the memories
agreeing with $Q$ on the most subspaces, possibly on different subsets of
them, and the output is their union as before. \\


Note for comparison, in a Willshaw net \cite{Willshaw1969} the synapses are the clipped co-occurrences
$\mathcal{W}_{kl} = \min\bigl(1, \sum_\mu D_{\mu k} D_{\mu l}\bigr)
        = \max_\mu D_{\mu k} D_{\mu l}$
and a cue $Q$
thresholded at $|Q|$ activates unit $l$ when
$\sum_{k \in Q} \max_\mu D_{\mu k} D_{\mu l} = |Q|$, i.e.\ when
$\forall k \in Q\ \exists \mu : \{k,l\} \subseteq \supp(\mathbf{d}_\mu)$.
The DAN exchanges the maximum and the sum: by \eqref{eq:max_rule} it
thresholds $\max_\mu \sum_{k \in Q} D_{\mu k} D_{\mu l}$, which for a
consistent cue reaches $|Q|$ iff
$\exists \mu\ \forall k \in Q : \{k,l\} \subseteq \supp(\mathbf{d}_\mu)$.
Since $\max_\mu \sum_k \le \sum_k \max_\mu$, the Willshaw output contains
\eqref{eq:condsupport}; the excess consists of units whose co-occurrences
with the cue are spread across different memories, and it grows with the
load as $W$ fills in. For example, with stored memories
(red, circle, big), (red, square, small) and (blue, circle, small), the cue
\{red, circle\} retrieves only ``big'' from the DAN, while a Willshaw net
also activates ``small'', which co-occurs with red and with circle but
never with both.


\subsection{Two distances}
\label{sec:twodist}

The output of a query is therefore described by two quantities. The first
is the mismatch $u = |Q| - o^\star$, the number of specified subspaces on
which the best stored memory disagrees with the cue. For a complete query it
is the defect count of \cref{sec:encoding}. The second is the ambiguity the
cue leaves, measured per subspace by
\begin{equation}
  H_i \equiv \ln |S_i| , \qquad H = \sum_{i=1}^{r} H_i .
  \label{eq:entropy}
\end{equation}
$H_i = 0$ iff subspace $i$ of the output is one-hot, and $H = 0$ iff the
output is a single valid memory. A complete query typically has $u \ge 0$
and $H = 0$, while a short consistent cue has $u = 0$ and $H > 0$. 
For example, the cue
(?, circle) in \eqref{eq:Dexample} gives $H_1 = \ln 2$, $H_2 = 0$. This quantity is therefore similar to a measure of entropy of the state.

\subsection{Search by pinning}
\label{sec:pinning}

The output can be refined by resolving one ambiguous subspace at a time.
Given a consistent cue $Q$ with output support $S$, choose a subspace $i$
with $|S_i| > 1$ and one of its active coordinates $a \in S_i$, i.e.\ one of
the values still allowed for feature $i$, and query again with
$Q \cup \{a\}$. We call this \emph{pinning} subspace $i$ to $a$. Note this reduces $H_i$ by $1$.

\begin{proposition}[Pinning]
\label{prop:pinning}
Let $Q$ be consistent and $a \in S_i$. Then $Q \cup \{a\}$ is consistent, its
winners are the previous winners that contain $a$, and
\begin{equation}
  o^\star \to o^\star + 1, \qquad
  S_l \to S_l' \subseteq S_l \ \ \forall l, \qquad
  |S_i'| = 1 .
  \label{eq:pinning}
\end{equation}
Hence $\EDAN$ decreases by one and $H$ strictly decreases at each pin, and
repeated pinning reaches a single stored memory after at most $r - |Q|$
pins.
\end{proposition}

\begin{proof}
$a \in S_i$ means some winner contains $Q \cup \{a\}$, so the new cue is
consistent, and by \cref{prop:condsupport} its winners are the memories
containing $Q \cup \{a\}$, a subset of the old winners. Their union is a
subset of the old one in every subspace, and is $\{a\}$ in subspace $i$. Each
pin fixes one more subspace, so after pinning all unspecified subspaces the
cue is a complete stored memory.
\end{proof}

Note that pinning multiple subspace values simultaneously may produce a query which is not consistent. Even in such cases, the search never backtracks, so the process still guarantees $H\rightarrow 0$; but the final $u$ may be finite (implying a non-stored memory). By pinning one subspace value per step, the search zooms in slowly enough to converge to a stored memory. The search is exact for any order of pinning and any choice of values, different choices reach different stored completions of the original cue. 

Note that a Willshaw-type superset offers values that may not extend to any stored memory, so a pin can lead to an inconsistent cue. 

Further note that our stated guarantees rely on the union being exact. Circuit implementations with pure integer update rules natively enforce this guarantee. In the following section, we explore what happens if we generalize to gradient updates.


\section{Union retrieval in a continuous energy network}
\label{sec:e1}

The DAN computes its output by integer comparison. This section asks whether a gradient network with an energy can
also return the union on a tie and hold it there. The modern Hopfield
network cannot: at a tie it returns the average of the tied memories, and
that average is unstable. Replacing its linear feature activation with a
saturating one makes the union stable. We map the parameter range where
this works.

\subsection{One interaction, two feature layers}
\label{sec:twolayers}

We work in the two-layer formulation of \cite{KrotovHopfield2021}. Feature
neurons have internal state $\mathbf{v} \in \mathbb{R}^n$ and activation
$g_i = g(v_i)$; memory neurons, one per stored pattern, have activation
$\mathrm{softmax}(\beta \mathbf{D}\mathbf{g})$. Eliminating the fast memory
layer leaves the energy
\begin{equation}
  E(\mathbf{g}) = \sum_{i=1}^n \Psi(g_i)
  \;-\; \frac{1}{\beta} \ln \sum_{\mu=1}^m e^{\beta\, \mathbf{d}_\mu \cdot \mathbf{g}},
  \label{eq:energy-general}
\end{equation}
where $\Psi$ is the Legendre transform of the feature Lagrangian, so that
$\Psi'(g(v)) = v$. The first term is convex and the second concave. Each
synchronous update
\begin{equation}
  \mathbf{v} \leftarrow \mathbf{D}^\top \mathrm{softmax}(\beta \mathbf{D}\mathbf{g}),
  \qquad \mathbf{g} \leftarrow g(\mathbf{v}),
  \label{eq:update-general}
\end{equation}
is a step of the concave--convex procedure \cite{YuilleRangarajan2003}: it
minimizes the convex part plus the linearization of the concave part at the
current state. The energy therefore never increases, even for full
synchronous steps, and the iterates converge to stationary points of $E$
\cite{Sriperumbudur2009}.

The standard MHN \cite{Ramsauer2021} is the case $g(v) = v$,
$\Psi(g) = g^2/2$. As $\beta \to \infty$ the interaction term tends to
$-\max_\mu \mathbf{d}_\mu \cdot \mathbf{g} = \EDAN(\mathbf{g})$ for every
$\mathbf{g}$, ties included, since the correction is
$-\beta^{-1} \ln N \to 0$. So the DAN energy is the zero-temperature
interaction of every network of the form \eqref{eq:energy-general}; and the networks
in this family differ only in their feature layer. The feature layer decides
what happens at a tie.

\subsection{Preliminary: Union Symmetry Breaking}
\label{sec:ties}

Consider a tie between $2$ memories ${\bf d}_{A}$ \& ${\bf d}_{B}$ in the limit of large $\beta$. Following Eqn \ref{eq:update-general}, the output is the mean of the winning data members, which is an unstable stationary point. To demonstrate this, consider a small perturbation $\delta$ that breaks the symmetry between winning overlap scores: $o_A=o^*$ \& $o_B=o^*-\delta$. The softmax output $p_{\mu}(x)$ for winning memories follows 
\begin{eqnarray}
p_A(\beta o_A ; \delta) &=& \frac{1}{1+e^{-\beta\delta} + R} \\
p_B(\beta o_B ; \delta) &=& \frac{e^{-\beta\delta}}{1+e^{-\beta\delta} + R} 
\end{eqnarray}
where $R$ is exponentially small contribution which we henceforth drop. Notice that setting $\delta=0$ returns the mean output; which becomes $1$ for elements of ${\bf v}$ which are shared, and is $1/2$ for non-shared (a.k.a private features). Now taking $\delta>0$: Note that the shared feature output is independent of $\delta$; but the private feature weights are the $p_{\mu}$, which begin to shift in favor of $A$, i.e $p_A>p_B$. 

This informs us that we can define the difference in their private feature activations, 
\begin{eqnarray}
\Delta(\delta) := g(p_A)-g(p_B) ,
\end{eqnarray}
as an "order parameter" which quantifies the degree of tie breaking. For a MHN with $g(v)=v$, this reduces to 
\begin{eqnarray}
p_A-p_B = \frac{1-e^{-\beta\delta}}{1+e^{-\beta\delta}} = \tanh\Big(\frac{\beta\delta}{2}\Big) \simeq \frac{\beta\delta}{2} 
\end{eqnarray}
after a single update. Hence the mean is unstable for $\beta>2\delta^{-1}$.

\subsection{Numerics}

To see how the activation changes this picture, we simulate the E1 network, $g(v)=e^{-y/v}$. We store $N_m = 20$ memories. Two targets, ${\bf d}_A$ \& ${\bf d}_B$, have $20$ active features each, $10$ of them shared, so each has $u = 10$ private features. The other $18$ are distractors. Each distractor ${\bf d}_\mu$ has two disjoint sets of features: those inside the union $\overline{\mathcal{P}}_\mu = \mathrm{supp}({\bf d}_\mu)\cap(A\cup B)$, \& its private features $\mathcal{P}_\mu = \mathrm{supp}({\bf d}_\mu)\cap(A\cup B)^c$. Here each has $|\overline{\mathcal{P}}_\mu| = 4$ features drawn at random from $A\cup B$, and $|\mathcal{P}_\mu| = 16$ private features that no other memory holds\footnote{We choose the private sets of different distractors to be disjoint, so that $v_i = \sum_\nu p_\nu D_{\nu i}$ contains a single term, $v_i = p_\mu$, for $i\in\mathcal{P}_\mu$, and each distractor obeys its own map $F$ (discussed below). The distractors still interact through the global normalization $Z$, such that one switching on lowers the weights of the others. This constraint on distractor memories is done to make the corresponding analytics simpler. More generally we find that distractors that share private features act together and leak sooner; numerically this moves only the leak boundary, by roughly the number of distractors sharing a feature, and leaves the rest of the phase diagram unchanged.} ($n = 318$ features in total). At the union state the targets have overlap $o^* = 20$ and each distractor $o_{\overline{\mathcal{P}}} = 4$, i.e. an overlap gap $\Delta o_{\overline{\mathcal{P}}} = 16$.

We start at the union with a small perturbation that breaks the $A$--$B$ symmetry,
\begin{eqnarray}
g_i^{(0)} = {\bf 1}_{i\in A\cup B}\,\big(1-\epsilon\,\xi_i\big) ,
\end{eqnarray}
with $\xi_i$ uniform on $[0,1]$ and $\epsilon = 10^{-3}$, and iterate Eqn \ref{eq:update-general} to convergence ($\max_i|\Delta g_i| < 10^{-10}$, at most $5000$ steps). The final state is labelled \emph{leak} if any distractor-private feature has $g_i > 1/2$; otherwise \emph{union} if the mean $g$ on the $A$-private and on the $B$-private features both exceed $1/2$ (i.e. $\Delta \to 0$); and otherwise \emph{single} (i.e. $|\Delta| \to 1$). We use a $33\times31$ log-spaced grid, $\beta\in[0.2,316]$ and $y\in[10^{-5},0.2]$, with a majority vote over $3$ perturbations per cell.

\begin{figure}[t]
  \centering
  \includegraphics[width=0.55\linewidth]{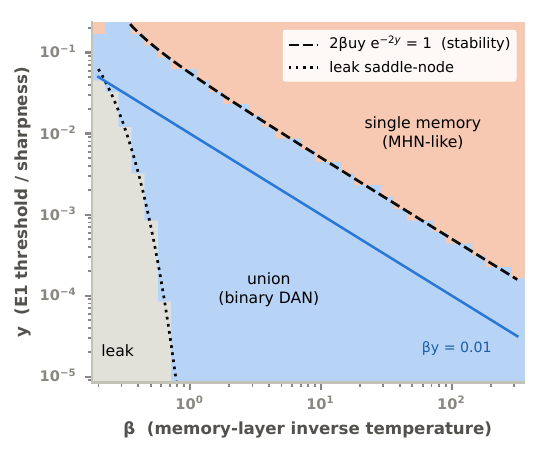}
  \caption{Phase diagram of the E1 network, $g(v)=e^{-y/v}$, started at the union of two tied memories
  ($u=10$, $N_m=20$, $\Delta o_{\overline{\mathcal{P}}}=16$). Each cell is labelled by the converged state:
  union (blue), single memory (orange), or leak of distractor features (grey). Dashed: union stability,
  $2\beta u y e^{-2y}=1$ ($\lambda_q=0$). Dotted: leak boundary $y_L$. Solid blue: the path $\beta y=0.01$ used in
  Fig.~\ref{fig:wildcard}.}
  \label{fig:phase-e1}
\end{figure}

Fig \ref{fig:phase-e1} shows the resulting diagram, which demonstrates a wide region of stability in $(\beta,y)$. For fixed $\beta$ and sweeping $y$ we can move through the different phases. Large $y$ causes the union to collapse onto a single memory, as in the standard MHN. Lowering $y$ crosses a boundary into union stable regime; but for too small $y$ the activation is so sharp that the exponentially small weights $p_{\mu}$ of the distractors switch on their private features, and the output leaks. Note that this leak doesn't break the tie symmetry between attractors $A$ \& $B$; instead the activation is tied but technically "non-union" in the sense of taking values other than $0$ or $1$.

\subsection{Energy Extrema \& Union Stability-Instability Phase Boundary}

Note that the update dynamics are energy minimizing []. Thus we can understand the stability/instability of stationary points (${\bf g}^*$) by classifying the character of energy extrema about those points ($E({\bf g}^*+\delta {\bf g})$). 


At a stationary point the gradient vanishes, which returns
\begin{eqnarray}
v_i = \frac{1}{\beta}\frac{\partial \ln Z}{\partial g_i} = \sum_\mu p_\mu D_{\mu i} , \qquad p_\mu = \frac{e^{\beta o_\mu}}{Z} ,
\end{eqnarray}
which is exactly the fixed point of Eqn \ref{eq:update-general}. Hence the stability of ${\bf g}^*$ is set purely by the Hessian. The ${\bf g}^*$ is stable if $H$ is positive definite, and unstable if $H$ has any negative eigenvalue.

Now return to the $2$-way tie with $o_A = o_B = o^*$. Dropping the non-winners ($R\to 0$) and expanding to second order in $\delta{\bf g}$ gives
\begin{eqnarray}
\ln Z({\bf g}^* + \delta{\bf g}) &\simeq& \beta o^* + \ln \sum_{w=A,B} e^{\beta D_{wi}\delta g_i} \nonumber \\
&\simeq& \beta o^* + \ln 2 + \frac{\beta}{2}\,(D_{Ai} + D_{Bi})\,\delta g_i + \frac{\beta^2}{8}\, q_i q_j\, \delta g_i \delta g_j ,
\end{eqnarray}
where we define $q_i \equiv D_{Ai} - D_{Bi}$, which is $+1$ on $A$-private features, $-1$ on $B$-private features, and $0$ otherwise (hence $q_i q_i = 2u$). The stationary condition then returns $v_i^* = \tfrac{1}{2}(D_{Ai} + D_{Bi})$, i.e. the mean state, which is $1$ on shared features \& $1/2$ on private features. The Hessian about this point is
\begin{eqnarray}
H_{ij} = \delta_{ij}\, \frac{dv_i}{dg_i} - \frac{\beta}{4}\, q_i q_j .
\end{eqnarray}
Notice that the second term is an outer product $q_i q_j$, and so it acts only along $q$. Since $q$ vanishes on the shared features, and $v_i = 1/2$ on every private feature, $q$ is an exact eigenvector of $H$ with
\begin{eqnarray}
H_{ij}\, q_j = \lambda_q\, q_i , \qquad \lambda_q = \frac{dv}{dg}\Big|_{v=1/2} - \frac{\beta u}{2} ,
\end{eqnarray}
while any direction orthogonal to $q$ only sees the first term, with eigenvalues $dv_i/dg_i > 0$ for a monotonic $g$. This informs us that the only possible unstable direction is the one which pushes the private features of $A$ up \& those of $B$ down (or vice versa), and so the mean is stable iff $\lambda_q > 0$.

For a MHN with $g(v) = v$ we have $dv/dg = 1$, so $\lambda_q = 1 - \beta u/2$ and the mean is unstable for $\beta > 2/u$; in agreement with the single-update argument above. For the E1 activation $g(v) = e^{-y/v}$ we instead have
\begin{eqnarray}
\frac{dv}{dg} = \frac{v^2}{y}\, e^{y/v} \quad\Rightarrow\quad \lambda_q = \frac{e^{2y}}{4y} - \frac{\beta u}{2} ,
\end{eqnarray}
and so the union is stable iff
\begin{eqnarray}
2\beta u\, y\, e^{-2y} < 1 ,
\end{eqnarray}
which is the dashed boundary in Fig. \ref{fig:phase-e1}. Notice that the activation function enters only through $dv/dg$ at the private feature value $v = 1/2$. For small $y$ the activation is saturated there, i.e. $g(1/2) = e^{-2y} \simeq 1$, and so its slope $dg/dv = 4y\,e^{-2y}$ is small. Hence a shift in the weights $p_A$ \& $p_B$ barely changes the private feature activations, and the imbalance between $A$ \& $B$ is not amplified---this is what stabilizes the union at fixed $\beta$. 


\subsection{Distractor Leak and Bistability}
\label{sec:leak}

The leak comes from the non-winners, which we dropped above. Take a distractor ${\bf d}_\mu$. Its features split into those inside the union, $\overline{\mathcal{P}}_\mu = \mathrm{supp}({\bf d}_\mu)\cap(A\cup B)$, and its private features, $\mathcal{P}_\mu = \mathrm{supp}({\bf d}_\mu)\cap(A\cup B)^c$. In our construction the private sets of different distractors are disjoint, so for $i\in\mathcal{P}_\mu$ the update gives $v_i = p_\mu$. The overlap of the distractor is then
\begin{eqnarray}
o_\mu = o_{\overline{\mathcal{P}}} + |\mathcal{P}_\mu|\, g(p_\mu) ,
\end{eqnarray}
with $o_{\overline{\mathcal{P}}}\simeq|\overline{\mathcal{P}}_\mu|$ for small $y$. Keeping only $A$ \& $B$ in $Z$, one update maps the distractor weight to
\begin{eqnarray}
p_\mu \leftarrow F(p_\mu) = p_0 \exp\!\big(a\, e^{-y/p_\mu}\big), \qquad p_0 = \tfrac12 e^{-\beta \Delta o_{\overline{\mathcal{P}}}}, \qquad a = \beta|\mathcal{P}_\mu| ,
\label{eq:Fmap}
\end{eqnarray}
where $\Delta o_{\overline{\mathcal{P}}} = o^* - o_{\overline{\mathcal{P}}}$. The factor $p_0$ is the weight from the partial match, and the exponential is the boost from the distractor's own private features.

\begin{figure}[t]
  \centering
  \begin{subfigure}[t]{0.48\linewidth}
    \centering
    \includegraphics[width=\linewidth]{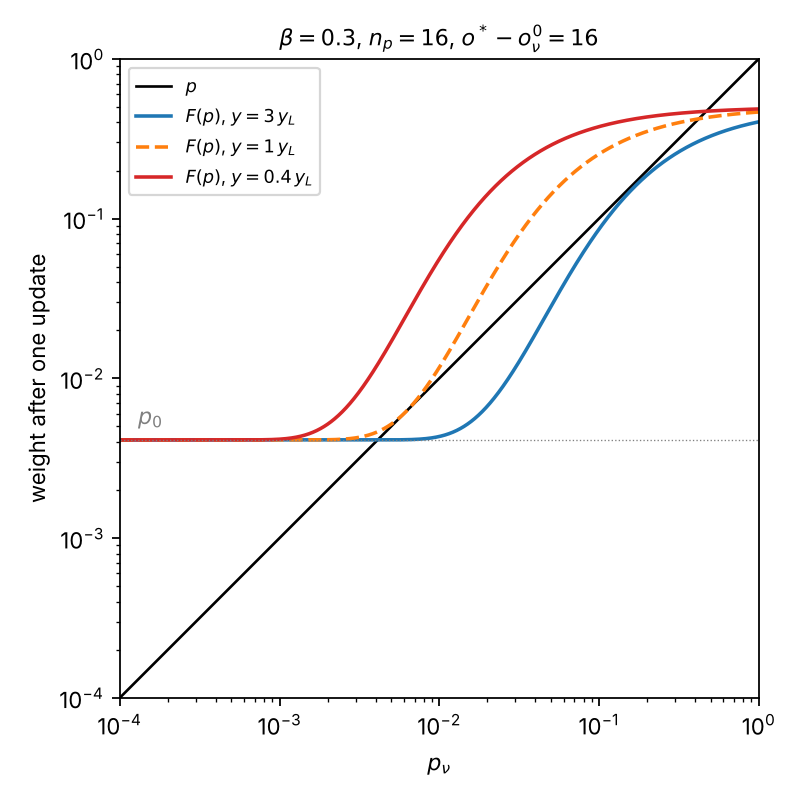}
    \caption{}
    \label{fig:Fmap}
  \end{subfigure}\hfill
  \begin{subfigure}[t]{0.48\linewidth}
    \centering
    \includegraphics[width=\linewidth]{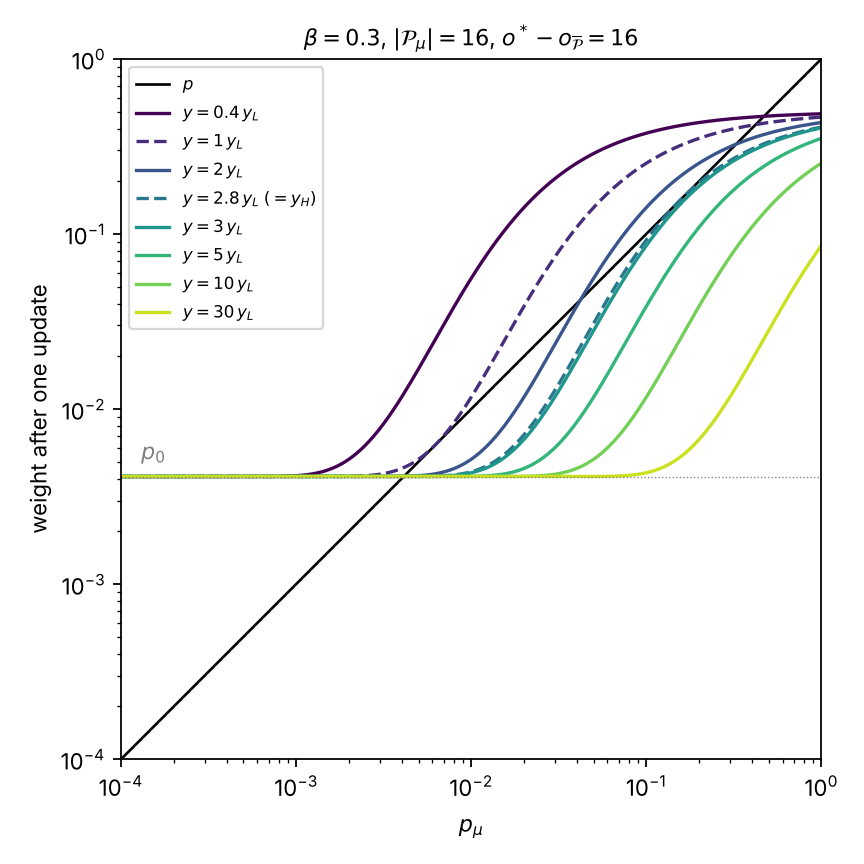}
    \caption{}
    \label{fig:Fmap-sweep}
  \end{subfigure}
  \caption{One-update map $F(p_\mu)$ of a distractor's weight (Eqn~\ref{eq:Fmap}) at $\beta=0.3$, against the
  diagonal; fixed points are the crossings. (a) Above $y_L$ (blue) the curve crosses at $p\simeq p_0$, the union;
  at $y_L$ (dashed) it is tangent there; below $y_L$ (red) only the high, leaked crossing remains.
  (b) $y$ from $0.4\,y_L$ to $30\,y_L$. Increasing $y$ shifts the S-curve to the right. For $y_L<y<y_H$
  there are three crossings: the union (low, stable), an unstable middle point, \& the leaked state (high, stable).
  At $y_H\approx2.84\,y_L$ the middle \& high crossings merge, \& above it only the union remains.}
  \label{fig:Fmap-pair}
\end{figure}

The stationary points are the solutions of $F(p) = p$, i.e. the crossings of $F$ with the diagonal in Fig. \ref{fig:Fmap}. A crossing is stable if $F'(p) < 1$ there. $F$ is S-shaped. It is flat at $p_0$ for $p \ll y$, where the private features are off, and saturates at $p_0 e^{a}$ for $p \gg y$, where they are on. For large $y$ the only crossing is at $p\simeq p_0$, which is the union. Lowering $y$ shifts the S to the left, until the low crossing merges with an unstable middle crossing and disappears. Below this $y_L$ the distractor leaks.

A crossing appears or disappears where $F$ is tangent to the diagonal, i.e. $F(p) = p$ and $F'(p) = 1$. With $x = y/p$ these become
\begin{eqnarray}
a\, x\, e^{-x} = 1 , \qquad y = x\, p_0\, e^{1/x} .
\end{eqnarray}
For $a > e$ the first equation has two roots, $x_- < 1 < x_+$, and so there are two boundaries,
\begin{eqnarray}
y_L = x_+\, p_0\, e^{1/x_+} , \qquad y_H = x_-\, p_0\, e^{1/x_-} .
\end{eqnarray}
The union disappears at $y_L$, and the leaked state disappears at $y_H > y_L$ (Fig. \ref{fig:Fmap-sweep}). In between, both are stable; i.e. the network is bistable, and the output depends on where it starts.

\begin{figure}[t]
  \centering
  \includegraphics[width=\linewidth]{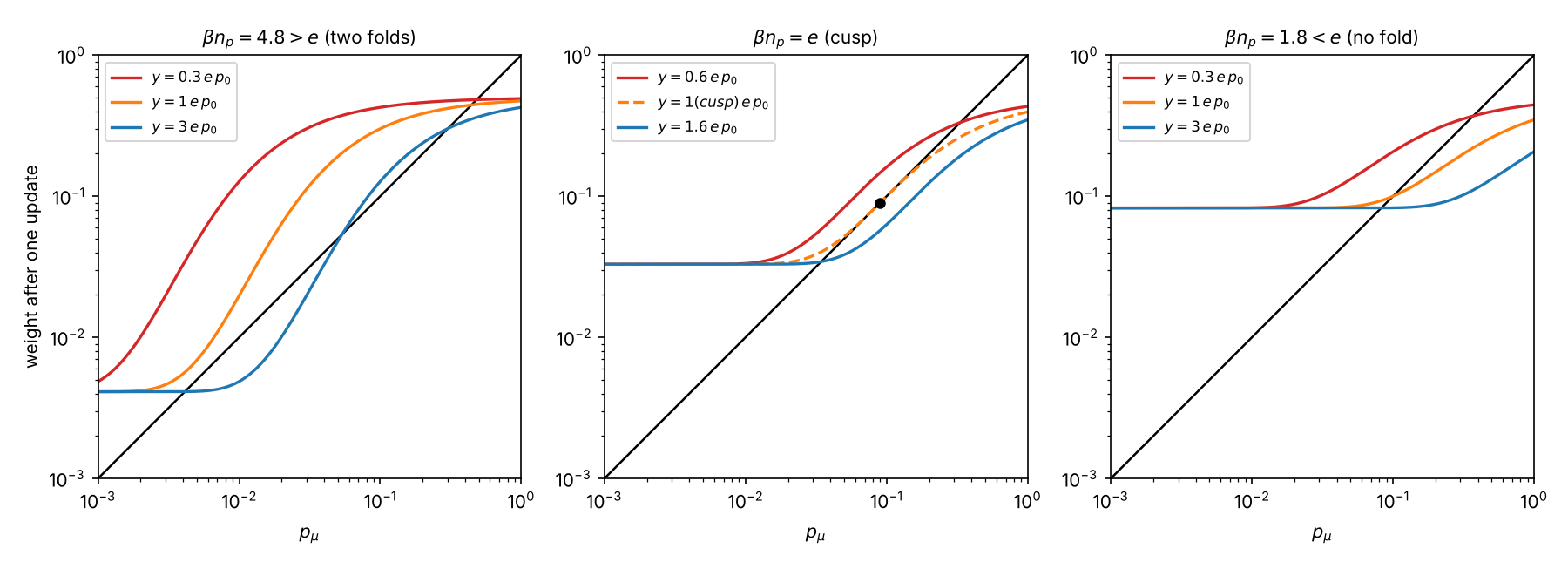}
  \caption{$F(p_\mu)$ above, at and below the cusp $a=\beta|\mathcal{P}_\mu|=e$, for $y$ around $e\,p_0$.
  For $a>e$ (left) the steepest slope of $F$ exceeds $1$ and three crossings are possible. At $a=e$ (centre)
  the steepest point touches the diagonal with slope $1$ (dot, $y=e\,p_0$). For $a<e$ (right) there is a single
  crossing for every $y$, and no hysteresis.}
  \label{fig:Fmap-cusp}
\end{figure}

The two roots merge at $a = e$, which gives a cusp at $\beta_c = e/|\mathcal{P}_\mu|$ (Fig. \ref{fig:Fmap-cusp}). For $\beta < \beta_c$ the slope of $F$ never reaches $1$, there is only one crossing, and there is no hysteresis. For $\beta > \beta_c$ the window opens and widens quickly, since $y_L \propto p_0$ falls exponentially in $\beta$ while $y_H \simeq 1/(2e\,\beta|\mathcal{P}_\mu|)$ falls only as $1/\beta$.


\subsection{Hysteresis}
\label{sec:hysteresis}

\begin{figure}[t]
  \centering
  \includegraphics[width=\linewidth]{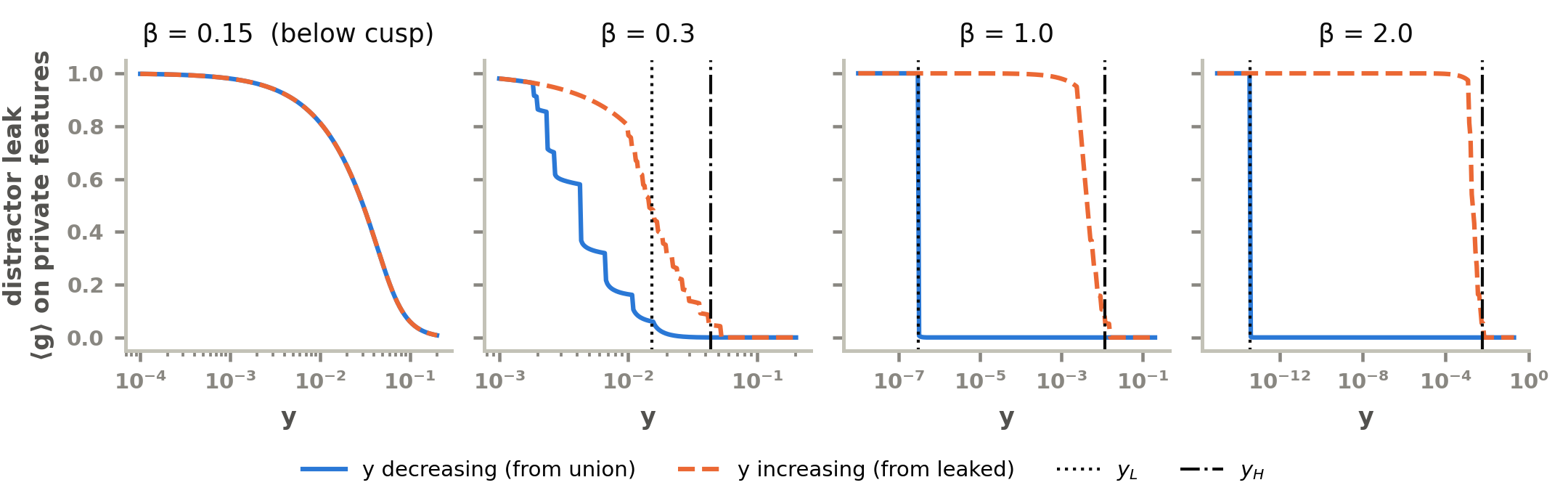}
  \caption{Adiabatic sweep of $y$ at fixed $\beta$. Each point starts from the converged state of the previous one;
  the order parameter is the mean activation on all distractor-private features. Blue: $y$ decreasing from the
  union. Orange (dashed): $y$ increasing from the leaked state reached at the bottom of the sweep. Dotted: $y_L$;
  dash-dot: $y_H$. Below the cusp ($\beta=0.15<\beta_c$) the two paths coincide. Above it they separate: the
  union leaks at $y_L$, and the leak persists on the way back up to $\approx0.3\,y_H$, where all $18$ distractors
  share $Z$. Near the cusp ($\beta=0.3$) distractors switch on one at a time; at larger $\beta$ they switch together.}
  \label{fig:sweep}
\end{figure}

To see the hysteresis directly we instead fix $\beta$ and sweep $y$ slowly (Fig. \ref{fig:sweep}). Starting from the union at $y = 0.2$, we lower $y$ in $240$ log-spaced steps to $\approx y_L/10$, and then raise it back. At each step the network starts from the converged state of the previous step (with a $10^{-6}$ perturbation), so $y$ only changes between stationary points. We record the mean activation on all distractor-private features, which is $0$ at the union and $1$ when every distractor has leaked.

Below the cusp ($\beta = 0.15$) the two sweeps coincide. The private features switch on smoothly as $y$ falls, and switch off along the same curve as $y$ rises; i.e. there is a single crossing of $F$ for every $y$. Above the cusp the sweeps separate. For $\beta = 1$ and $2$ the downward sweep stays at the union until $y_L$, and then jumps to the leaked state in a single step ($3.1\times10^{-7}$ vs.\ $y_L = 3.0\times10^{-7}$ at $\beta = 1$). On the way back up the leak persists far above $y_L$, and only switches off near $0.35\,y_H$. 

Near the cusp ($\beta = 0.3$) the downward sweep is a staircase. The first distractor switches on at $y_L$. Once on, its overlap $o_{\overline{\mathcal{P}}} + |\mathcal{P}_\mu| = 20$ ties with the winners, so it enters $Z$ with full weight and lowers the weight of every other distractor by $\approx 2/(2+\ell)$. Each further distractor therefore needs a lower $y$, and the rest switch on one at a time down to $\approx 0.1\,y_L$. The order in which they switch is set by small differences in $o_{\overline{\mathcal{P}}}$, of order $\beta y$, from whether their features in $A\cup B$ are shared ($g = e^{-y}$) or private ($g = e^{-2y}$). At larger $\beta$ these differences are negligible at $y_L$, and all distractors switch together.

\subsection{Partial cue completion}
\label{sec:wildcard}

Ties are rare for random cues, so benchmarks on random cues cannot separate union retrieval from nearest-neighbour retrieval. Partial cues on one-hot codes produce them naturally (\cref{prop:condsupport}). We store $N_m = 40$ random memories with $r = 8$ subspaces of $t = 6$ values, and issue $200$ cues that copy $1$--$3$ subspaces from a stored memory and leave the rest blank; $122$ of them tie, with up to $N = 12$ tied winners. The continuous networks start from the cue with a $10^{-3}$ perturbation, and their fixed points are thresholded at $1/2$.

\begin{figure}[t]
  \centering
  \includegraphics[width=\linewidth]{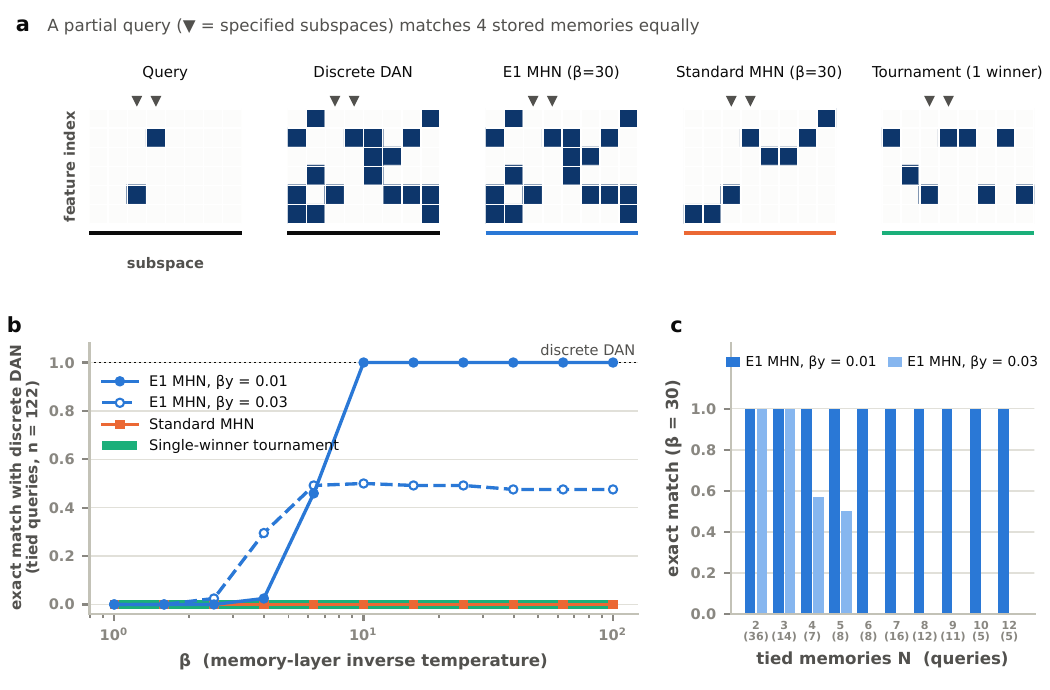} 
  \caption{Partial-cue retrieval in the E1 network along $\beta y=0.01$ (Fig.~\ref{fig:phase-e1}); compared to exact union rule (DAN), an exact single winner rule (tournament), \& $g(v)=v$ modern Hopfield network.}
  \label{fig:wildcard}
\end{figure}

Fig \ref{fig:wildcard} compares the binary DAN with the E1 network, the MHN, and a single-winner tournament. On cues with a unique match every model agrees with the DAN for $\beta \ge 10$. On tied cues, the MHN and the tournament never agree with it: the MHN collapses to a perturbation-chosen winner, and the tournament returns a fixed one. Along $\beta y = 0.01$, which lies inside the union region of Fig.~\ref{fig:phase-e1}, the E1 network reproduces the DAN on every tied cue for $\beta \ge 10$. Along $\beta y = 0.03$ agreement saturates near $50\%$, and ties of $N \le 3$ are retrieved and ties of $N \ge 6$ are lost. This is the $N$-way version of the stability condition of \cref{sec:e1}. 

\section{Union retrieval in hardware}
\label{sec:circuits}

The retrieval rule \eqref{eq:odef}--\eqref{eq:mu} maps onto a familiar
content-addressable memory pipeline \cite{Pagiamtzis2006, Mattausch2002}:
\begin{equation*}
  \text{query, memory} \;\to\; \text{similarity} \;\to\;
  \text{winner selection} \;\to\; \text{gate} \;\to\; \text{output},
\end{equation*}
with each memory's register also wired to the output through its gate
(Fig \ref{fig:circuit}). Each memory computes its overlap $o_j$ as a count of
AND matches; winner selection decides which gates open; and each output line
is the OR, over memories, of gate AND stored bit. Whether the pipeline
returns the union depends entirely on the winner-selection stage. We consider
a digital and an analog version. 

We treat both circuits at the level of their input--output behaviour. The digital mask is exact by construction; and for the analog stage we use the standard subthreshold model of a winner-take-all, a softmax of the inputs with Gaussian device mismatch \eqref{eq:wta-softmax}. 

\subsection{Digital winner mask}
\label{sec:digital}

A digital implementation computes $o^\star = \max_j o_j$ with a comparator
tree, compares every count with it, and opens the gates of all memories with
$o_j = o^\star$ \cite{Falkoff1962}. This winner mask is exactly
\eqref{eq:mu}: the output is the union for every query, and
\cref{thm:fixedpoint} guarantees that feeding it back changes nothing.

Two details matter. First, the comparator tree must pass on the best score $o^\star$ itself, so every memory can check whether it ties. Passing on the index of a winner instead picks one memory at a tie, which gives a Hamming network \cite{Lippmann1987}, not the DAN. Second, counts are integers from $0$ to $r$, so $\lceil\log_2(r+1)\rceil$ bits compare them exactly, independent of the number of stored memories. The strictly digital mechanism guarantees exact union behavior.

\subsection{Analog winner-take-all}
\label{sec:analog}

The analog version replaces the comparator tree with a winner-take-all (WTA) circuit, whose outputs drive a thresholded gate. Each memory's count sets the gate voltage of one branch of a subthreshold WTA, with a step $\Delta V$ per count, and all branches share a tail current $I_{\text{tot}}$. Memory $\mu$'s gate opens when its share of the current, $p_\mu = I_\mu/I_{\text{tot}}$, exceeds a threshold $\lambda$. Since subthreshold current is exponential in gate voltage, the shares are a softmax of the counts \cite{Elfadel1993},
\begin{equation}
  p_\mu = \mathrm{softmax}\bigl(\beta_{\text{eff}}(o_\mu + \epsilon_\mu)\bigr),
  \qquad \beta_{\text{eff}} = \frac{\kappa\,\Delta V}{U_T},
  \label{eq:wta-softmax}
\end{equation}
where $U_T$ is the thermal voltage and $\kappa$ the subthreshold slope factor. The offset $\epsilon_\mu$ is the branch's input-referred mismatch in units of counts. It is fixed per chip, and Gaussian with spread $\sigma = \sigma_V/\Delta V$ \cite{Kinget2005,PelgromTuinhoutVertregt1998}. We use this voltage-input WTA because it computes the same softmax as the memory layer of \cref{sec:e1}.\footnote{Current-input WTAs \cite{Lazzaro1989} compare ratios of currents rather than differences, so their per-count gain depends on the query.} The circuit therefore lets us ask which of the network's failure modes survive when the softmax is used once, without feedback.

\subsubsection{Correspondence with the E1 network}
\label{sec:analog-map}

\Cref{tab:e1-analog} pairs each element of the E1 network with its counterpart in the circuit. The gate threshold $\lambda$ plays the role of the activation threshold $y$, except that it is hard rather than soft. The two failure modes of \cref{sec:e1} both have counterparts. First, a memory outside the winners can pass the gate, which is the analogue of the leak. The hardest such memory to reject is a \emph{near-miss}, a memory whose count is one below the best, $o_\nu = o^\star - 1$; since counts are integers, any memory further behind has a smaller share. A near-miss passes the gate when its share
\begin{equation}\label{eq:wta-window} 
  p_{\text{nm}} = \frac{e^{-\beta_{\text{eff}}}}{N + R}, \qquad
  R = \sum_{\nu\notin W} e^{-\beta_{\text{eff}}(o^\star - o_\nu)},
\end{equation}
exceeds $\lambda$ \cite{Mattausch2002}. Second, a tied winner can fall below the gate, which is the analogue of collapse onto a single memory.

What does not carry over is everything that needs feedback. With no loop there is nothing to amplify, so the union cannot become unstable; and with no stored state the output cannot depend on history, so there is no bistability or hysteresis.

\begin{table}[t]
\centering
\small
\begin{tabular}{@{}p{0.42\linewidth}p{0.48\linewidth}@{}}
\toprule
E1 network (feedback) & Analog WTA and gate (single pass, fedforward) \\
\midrule
$\mathrm{softmax}(\beta\,\mathbf{o})$ & $\mathrm{softmax}\bigl(\beta_{\text{eff}}(\mathbf{o}+\boldsymbol{\epsilon})\bigr)$ \\
soft threshold $g(v) = e^{-y/v}$ & hard threshold $\lambda$ \\
leak: distractor weight turns on its features & a near-miss passes the gate, $p_{\text{nm}} > \lambda$ \\
collapse: tie imbalance grown by feedback & a fixed offset pushes a tied winner below $\lambda$ \\
union region in $(\beta, y)$ & retrieval window in $(\beta_{\text{eff}}, \lambda)$ \\
winners share weight $1/N$ & winners share current $I_{\text{tot}}/N$ \\
bistability, hysteresis & none (no feedback, no state history dependence) \\
\bottomrule
\end{tabular}
\caption{Correspondence between the E1 network and the analog circuit.}
\label{tab:e1-analog}
\end{table}

\subsubsection{Intrinsic closure}
\label{sec:closure}

\begin{figure}[t]
  \centering
  \includegraphics[width=\linewidth]{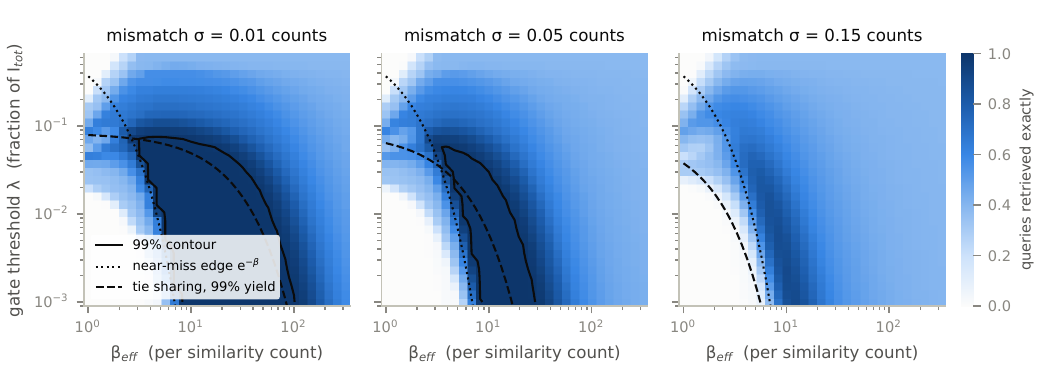}  
  \caption{Analog union-retrieval circuit. Each memory's count of matches sets the gate voltage of one branch of a
  subthreshold winner-take-all, with a step $\Delta V$ per count. The branches share a tail current
  $I_{\mathrm{tot}}$, so the branch currents are a softmax of the counts with gain
  $\beta_{\mathrm{eff}}=\kappa\Delta V/U_T$. A memory's gate opens when its current share exceeds $\lambda$, and the
  output is the OR over memories of gate AND stored bit. The circuit has no feedback.}
  \label{fig:wta-circuit}
\end{figure}

The two edges of Fig \ref{fig:wta-circuit} treat leak and collapse separately, and miss one effect. A near-miss with a positive offset is pushed toward the winners, while the weakest winner is pushed away from them. Measure offsets relative to the strongest winner on each query, and write $\epsilon^W_{\max}$ and $\epsilon^W_{\min}$ for the largest and smallest offsets among the tied winners. We define two chip-level spreads, in units of $\sigma$,
\begin{equation}
  \sigma\, c_{\text{nm}} = \max_{\text{queries, near-misses}} \bigl(\epsilon_{\text{nm}} - \epsilon^W_{\max}\bigr), \qquad
  \sigma\, c_{\text{tie}} = \max_{\text{queries}} \bigl(\epsilon^W_{\max} - \epsilon^W_{\min}\bigr),
\end{equation}
i.e. how far a near-miss can climb toward the strongest winner, and how far the weakest winner can fall below it. On every query the gap between the weakest winner and the strongest near-miss is then at least $1 - \sigma(c_{\text{nm}} + c_{\text{tie}})$ counts, and a single threshold separates them on every query only if
\begin{equation}
  \beta_{\text{eff}}\bigl[\,1 - \sigma(c_{\text{nm}} + c_{\text{tie}})\,\bigr] > \ln N_{\max} .
  \label{eq:wta-closure}
\end{equation}
If $\sigma \ge \sigma_c = 1/(c_{\text{nm}} + c_{\text{tie}})$, no gain and no threshold work. Notice that this limit does not involve $\beta_{\text{eff}}$ or $\lambda$: the offsets must not close the one-count gap between a winner and a near-miss \cite{Mattausch2002}. It is the analog counterpart of the digital requirement to resolve one count, inflated by the factor $c_{\text{nm}} + c_{\text{tie}}$ that comes from comparing many branches at once.

For the partial cues of \cref{sec:wildcard}, sampling chip offsets gives $c_{\text{nm}} + c_{\text{tie}} \approx 8$, i.e. $\sigma_c \approx 0.125$ counts. Simulated chips retrieve $99\%$\footnote{The spread $\epsilon_{\max}-\epsilon_{\min}$ among $N$ tied winners is the range of $N$ Gaussian offsets, with $\Pr(\epsilon_{\max}-\epsilon_{\min} \le r\sigma) = N\int_{-\infty}^{\infty}\varphi(x)\,[\Phi(x+r)-\Phi(x)]^{N-1}\,dx$, where $\varphi, \Phi$ are the standard normal density \& CDF \cite{Tippett1925, Pearson1942, Hartley1942}. For $N = 12$ its 99\% quantile is $r_{99} = 5.29$, \& its mean $3.26$.} of queries up to $\sigma = 0.10$, and lose the window between $0.10$ and $0.12$; lowering $\lambda$ by a further twelve decades barely helps. In volts the design rule is $\sigma_V \lesssim \Delta V/8$ for this query set. Both $N_{\max}$ and $c_{\text{nm}} + c_{\text{tie}}$ grow with the number of stored memories; for Gaussian offsets the latter is expected to grow only as $\sqrt{\ln N_m}$.

As in the E1 network, the tie size enters through the normalization: each winner carries share $1/N$ of $I_{\text{tot}}$. A gate referenced to the largest branch current, rather than to $I_{\text{tot}}$, would remove the $\ln N_{\max}$ term from \eqref{eq:wta-closure}, though not the closure itself; but we have not simulated such a gate.

\subsubsection{Counts measured in units of $\Delta V$}
Our subthreshold model makes a number of assumptions. First, $\sigma_V$ is set by the transistors through their area \cite{PelgromTuinhoutVertregt1998}, \& does not depend on $\Delta V$; only $\sigma\,\beta_{\text{eff}} = \kappa\,\sigma_V/U_T$ is a fixed device property. The $\sigma \propto 1/\Delta V$ should be understood as a consequence of the chosen step size $\Delta V$ (like a unit choice), where smaller $\Delta V$ means relatively larger effect due to fixed offset $\sigma_V$. All counts lie in the subthreshold range, $r\,\Delta V \lesssim V_{\text{range}}$, which caps $\Delta V$ \& so sets the smallest attainable $\sigma \simeq \sigma_V\, r/V_{\text{range}}$. 

In brief, larger $\Delta V$ makes fixed device voltage offsets appear smaller; whereas smaller $\Delta V$ makes them appear larger. However, smaller unit counts are required in order for the device to distinguish a larger range of integer overlaps, and hence offset error sets a precision bound on the device.

\subsubsection{The E1 network on the same queries}
\label{sec:analog-vs-e1}

\begin{figure}[t]
\centering
\includegraphics[width=\linewidth]{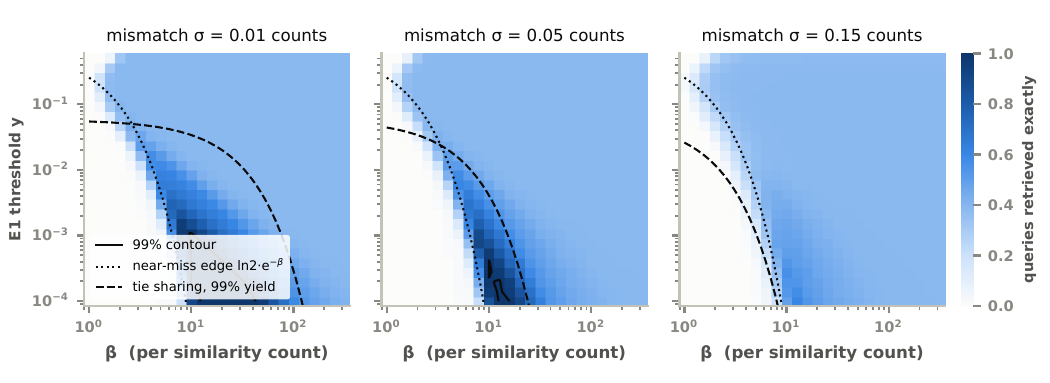}
\caption{E1 network on the partial-cue queries with per-chip score offsets of spread $\sigma$ (same layout as
\cref{fig:wta}). Colour: fraction of the 200 queries whose converged state equals the discrete-DAN output,
averaged over 4 chips. Solid: $99\%$ contour. Dotted and dashed: the circuit's edges with
$\lambda = y/\ln 2$. The upper edge of the E1 window follows $\beta y \approx \text{const}$, the union-stability
limit absent in the circuit. Contours end on the right at the bottom of the $y$ grid.}
\label{fig:e1-window}
\end{figure}

To compare the two directly, we run the E1 network of \cref{sec:e1} on the partial cues of
\cref{sec:wildcard} with the circuit's offset model, $p = \mathrm{softmax}\bigl(\beta(\mathbf{o}+\boldsymbol{\epsilon})\bigr)$,
$\epsilon_\mu \sim \mathcal N(0,\sigma^2)$ fixed per chip, and iterate CCCP from the query to convergence.
A feature is read as on when $g > \tfrac12$. For a feature held by a single memory, $v = p_\mu$, so this
readout is a gate on the share, $p_\mu > y/\ln 2$: the E1 threshold maps onto the circuit's as
$\lambda \leftrightarrow y/\ln 2$. Substituting into \eqref{eq:wta-window} gives the near-miss edge
$y > \ln 2\, e^{-\beta}$ and the tie-sharing edge $y < \ln 2\, e^{-\beta\sigma r_{99}}/N_{\max}$
(\cref{fig:e1-window}, dotted and dashed).

\Cref{fig:e1-window} shows the fraction of queries that the E1 network retrieves exactly, i.e.\ whose converged
state matches the discrete DAN on every feature. The window closes with mismatch as in the circuit, but it is
narrower. At $\sigma = 0.01$ the E1 network retrieves $99\%$ of queries for $\beta \approx 10$--$40$, against
$\beta_{\text{eff}} \approx 3$--$100$ for the circuit; at $\sigma = 0.05$, $\beta \approx 10$--$16$ against
$4$--$26$; at $\sigma = 0.15$ neither has a window (best $0.60$ for E1, $0.90$ for the circuit).

The lower edge follows the near-miss bound. The upper edge does not follow the tie-sharing bound: it lies well
below it, along $\beta y \approx \text{const}$ ($\approx 0.011$ at $\sigma = 0.01$, $\approx 0.005$ at
$\sigma = 0.05$). This is the edge that the circuit lacks. With feedback, a union of up to $N_{\max}$ tied
winners must also be stable against the symmetry-breaking instability of \cref{sec:e1}, whose gain grows with
$\beta y$; offsets seed that instability, so the constant falls with $\sigma$. Setting $c/\beta = \ln 2\,
e^{-\beta}$ places the left tip of the window at $\beta \approx 8$, as observed. A second difference is that an
E1 feature sums the weights of every memory that holds it, $v_i = \sum_\mu D_{\mu i}\, p_\mu$, so near-misses
that share a feature can switch it on before any one of them passes the gate.

The single-pass circuit is therefore the more tolerant of the two---it keeps the leak and tie-sharing edges of
the E1 network and drops the stability edge, which is the price of feedback.

\section{Discussion}
\label{sec:discussion}

A tie is a symmetric input, as nothing in the cue distinguishes the tied winners. This makes it a probe that can be applied to any implementation, and asks what (if anything) breaks the input symmetry. A digital rule preserves the symmetry exactly, because it compares integers, and hence the most robust at a device level. For analog winner-take-all selection, static device offset plays the role of disorder, which explicitly breaks the tie. This contrast with continuous networks, where feedback grows small perturbations, and the symmetry is broken spontaneously.

Nevertheless, the same retrieval rule can be shared by models that differ in where selection lives: as a distinct operational stage, or as a dynamic fixed point. Even though they share overlapping components (softmax activation \& gate), the mechanisms of retrieval are fundamentally different, which informs how the symmetry breaking manifests. Selection as a fixed point of a loop adds failure modes that no stage can have: an instability \& a dependence on history. The boundaries shared by both belong to the soft selection followed by a threshold, while the boundaries specific to the MHN belong to its recurrence.

This reverses a common intuition about recurrence in associative memory. Feedback is usually what lets a network clean up a cue by iterating toward a stored pattern, but this holds only if output to be retrieved is a stable fixed point. As we showed, this can be repaired by the correct choice of feature activation. But from a different view, the union is already a fixed point after one step (\cref{cor:convergence}), and hence further iterations have nothing to improve. The loop is then only a liability, so if the goal is to preserve ambiguity, then a feedforward implementation is the more faithful one.

More broadly, ties offer a way to study \& compare memories architectures via the symmetry of their response than by their accuracy on typical cues. Typical cues have a unique best match, for which binary \& continuous memories agree. It is on degenerate cues, which partial cues generally produce, that their mechanisms separate. We expect the same probe to be useful wherever soft selection is iterated, such as stacked attention layers, where the question of whether tied keys stay tied mirrors the same structure studied here.

\section{Conclusion}
\label{sec:conclusion}

Ties separate how memories select. A binary rule returns the union of the tied winners, which supports an exact feature-wise search for partial cues. In a modern Hopfield network the tied state is unstable at large $\beta$, \& a gate on the features stabilizes it within a window of $y$, bounded by a leak that comes with bistability, hysteresis, \& a cusp. A single-pass analog WTA with a gate shares the static failure modes but not the instability or hysteresis; \& device mismatch, measured against the voltage step per count, sets a precision floor that no choice of threshold removes.


\appendix
\section{Encoding formalism}
\label{app:formalism}

\subsection{Latent space construction}
\label{app:latent}

Each data member $\mathbf{c}_\mu \in C$ is a tuple of $r$ features, $\mathbf{c}_\mu = (\mathbf{x}_{1,\mu}, \mathbf{x}_{2,\mu}, \dots, \mathbf{x}_{r,\mu})$, with $\mathbf{x}_{i,\mu} \in X_i$, where $X_i$ is the $i$th feature domain in the original space. We construct a \textit{binary subspace} for each original feature that preserves orthogonality between unique instances of that feature. To demonstrate the construction, we execute each mapping on the synthetic dataset of \eqref{eq:Dexample}:
\begin{equation}
C^* =
    \begin{pNiceMatrix}[first-row]
    X_1 & X_2\\
    \text{red} & \text{circle} \\
    \text{blue} & \text{circle} \\
    \text{green} & \text{square} \\
    \text{yellow} & \text{square} \\
\end{pNiceMatrix}
\end{equation}

Formally, we define the mapping $\theta_i$ that maps each original feature $\mathbf{x}_{i,\mu} \in \mathbf{c}_\mu$ to the associated feature in the feature latent space:
\begin{equation}
\theta_i:\mathbf{x} \mapsto \mathbf{v}, \ \ \mathbf{x} \in X_i, \ \ \mathbf{v} \in V_i \equiv \text{span}\{ \mathbf{e}_1^{t_i}, \mathbf{e}_2^{t_i}, \dots, \mathbf{e}_{t_i}^{t_i}\}, \qquad
\theta_i(\mathbf{x}_{i,\mu}) = \mathbf{v}_{i,\mu} ,
\label{eq:theta}
\end{equation}
where $\mathbf{e}_k^{t_i}$ is the $k$th basis vector of $V_i$, and $t_i$ denotes the number of \textit{unique} instances in $X_i$. $\theta_i$ also ensures that the subspaces $V_i$ are ordered, and maps each feature in the original data member to its corresponding basis vector in $V_i$. Acting with $\theta_i$ on each of $X_1$ and $X_2$:
\begin{equation}
\theta_1(
\begin{pNiceMatrix}[first-row]
    X_1 \\
    \text{red} \\
    \text{blue} \\
    \text{green} \\
    \text{yellow} \\
\end{pNiceMatrix}
) =
\begin{pNiceMatrix}[first-row]
    \text{red} & \text{blue} & \text{green} & \text{yellow} \\
    1 & 0 & 0 & 0 \\
    0 & 1 & 0 & 0 \\
    0 & 0 & 1 & 0 \\
    0 & 0 & 0 & 1 \\
\end{pNiceMatrix},
\qquad
\theta_2(
\begin{pNiceMatrix}[first-row]
    X_2 \\
    \text{circle} \\
    \text{circle} \\
    \text{square} \\
    \text{square} \\
\end{pNiceMatrix}
) =
\begin{pNiceMatrix}[first-row]
    \text{circle} & \text{square} \\
    1 & 0  \\
    1 & 0  \\
    0 & 1  \\
    0 & 1  \\
\end{pNiceMatrix},
\end{equation}
where each row is a different $\mathbf{v}_{i,\mu}$, and the labels above the resultant matrices denote the instance from $X_i$ that the corresponding column is associated with. This results in
\begin{equation}
|\supp(\mathbf{v}_{i,\mu})| = 1 ,
\label{eq:supp=1}
\end{equation}
where $\supp(\mathbf{v}_{i,\mu})$ denotes the set of nonzero indices of $\mathbf{v}_{i,\mu}$. This constraint enforces each data member to take on only one instance of each feature, and guarantees that all $\mathbf{v}_{i,\mu}$ are one-hot vectors. Similarity within a subspace is the inner product between basis vectors,
\begin{equation}
\mathbf{e}_k^{t_i} \cdot \mathbf{e}_{k'}^{t_i} = \delta_{kk'} .
\label{eq:basis_ortho}
\end{equation}

We use a subspace-wise indicator to map a set of indices $S_i$ in the $i$th subspace to its corresponding vector in $V_i$,
\begin{equation}
\mathbf{1}_{S_i} \equiv \sum_{k \in S_i} \mathbf{e}_k^{t_i} \in V_i .
\label{eq:ind_sub}
\end{equation}
We then define the total latent space $V$ as the direct sum of all $r$ subspaces,
\begin{equation}
V \equiv \bigoplus_{i=1}^{r} V_i = \text{span}\{\mathbf{e}_1^{n}, \mathbf{e}_2^{n}, \dots, \mathbf{e}_{n}^{n}\}, \qquad n = \sum_{i=1}^r t_i ,
\label{eq:Vdef}
\end{equation}
where $\mathbf{e}_l^{n}$ denotes the basis vectors of $V$, which preserve the orthonormality of the basis vectors in each $V_i$. There consequently exists a bijective map $\zeta_i$ from the basis vectors of the feature latent space to those of the total latent space,
\begin{equation}
\zeta_i: V_i \to V, \qquad \zeta_i(\mathbf{e}_k^{t_i}) = \mathbf{e}_{T_i+k}^n, \qquad T_i \equiv \sum_{h < i} t_h .
\label{eq:zeta}
\end{equation}
For example, in $C^*$,
\begin{equation}
V = V_1 \oplus V_2 =
\begin{pNiceMatrix}
    \text{red} & \text{blue} & \text{green} & \text{yellow} & \text{circle} & \text{square} \\
\end{pNiceMatrix},
\end{equation}
\begin{equation}
\zeta_1(\mathbf{e}^{4}_2) = \zeta_1\begin{pNiceMatrix} 0 & 1 & 0 & 0 \end{pNiceMatrix}
= \begin{pNiceMatrix} 0 & 1 & 0 & 0 & 0 & 0 \end{pNiceMatrix}, \qquad
\zeta_2(\mathbf{e}^{2}_1) = \zeta_2\begin{pNiceMatrix} 1 & 0 \end{pNiceMatrix}
= \begin{pNiceMatrix} 0 & 0 & 0 & 0 & 1 & 0 \end{pNiceMatrix}.
\end{equation}

We define the map $\Theta$ that acts on a whole data member,
\begin{equation}
\Theta: \mathbf{c} \mapsto \mathbf{d}, \ \ \mathbf{c} \in C, \ \ \mathbf{d} \in V, \qquad
\Theta(\mathbf{c}_\mu) = \bigoplus_{i=1}^r \theta_i(\mathbf{x}_{i,\mu}) \implies |\supp(\mathbf{d}_\mu)| = r ,
\label{eq:Theta}
\end{equation}
where the implication is a consequence of \eqref{eq:supp=1}. Equivalently, $\mathbf{d}_\mu$ is a sum of global basis vectors,
\begin{equation}
\mathbf{d}_\mu = \sum_{i=1}^r \zeta_i(\mathbf{v}_{i,\mu}) .
\label{eq:dmap}
\end{equation}
For example,
\begin{equation}
\Theta\begin{pNiceMatrix} \text{red} & \text{circle} \end{pNiceMatrix}
= \begin{pNiceMatrix} 1 & 0 & 0 & 0 & 1 & 0 \end{pNiceMatrix}, \qquad
\Theta\begin{pNiceMatrix} \text{green} & \text{square} \end{pNiceMatrix}
= \begin{pNiceMatrix} 0 & 0 & 1 & 0 & 0 & 1 \end{pNiceMatrix}.
\end{equation}
The indicator map extends to the total latent space,
\begin{equation}
\mathbf{1}_S \equiv \sum_{l \in S} \mathbf{e}_l^n \in V ,
\label{eq:ind_tot}
\end{equation}
which maps a set of indices $S \subseteq \{1,\dots,n\}$ to its vector in $V$.

\subsection{Similarity}
\label{app:similarity}

The construction implies a notion of total similarity between data members,
\begin{equation}
\mathbf{d}_\mu \cdot \mathbf{d}_\nu = r \iff \forall i,\ \supp(\mathbf{v}_{i,\mu}) = \supp(\mathbf{v}_{i,\nu}) \iff \mathbf{d}_\mu = \mathbf{d}_\nu ,
\label{eq:self_dot}
\end{equation}
where $r$ is the number of features in the original space. In general,
\begin{equation}
\mathbf{d}_\mu \cdot \mathbf{d}_\nu = k, \qquad k \le r ,
\label{eq:general_dot}
\end{equation}
where $k$ is the number of subspaces that are equal between $\mathbf{d}_\mu$ and $\mathbf{d}_\nu$. In terms of supports, for a general binary $\mathbf{x}\in\{0,1\}^n$,
\begin{equation}
\mathbf{d}_\mu \cdot \mathbf{x} = |\supp(\mathbf{d}_\mu) \cap \supp(\mathbf{x})| \le r ,
\qquad
\mathbf{d}_\mu \cdot \mathbf{x} = r \iff \supp(\mathbf{d}_\mu) \subseteq \supp(\mathbf{x}) .
\label{eq:supportarg}
\end{equation}
The DAN is the matrix whose rows are the encoded data members,
\begin{equation}
\mathbf{D} \equiv
\begin{pmatrix}
\mathbf{d}_1 \\ \mathbf{d}_2 \\ \vdots \\ \mathbf{d}_{N_m}
\end{pmatrix} \in \{0,1\}^{N_m\times n},
\label{eq:Ddef}
\end{equation}
where $N_m$ is the number of data members. For the running example this is $\mathbf{D}^*$ of \eqref{eq:Dexample}.

\section{Defects and twisted translations}
\label{app:defects}

\subsection{Isometries and the reference memory}
\label{app:isometry}

Relabelling the values within a subspace preserves the Hamming distance \eqref{eq:rho}, and so does permuting subspaces of equal size.\footnote{For $t_i = t$ these generate the isometry group $S_t \wr S_r$ of the Hamming graph $H(r,t)$ \cite{BrouwerCohenNeumaier1989}.} Relabelling alone is transitive on $\mathcal{M}$, so any memory may be taken as a reference, and every statement about distances from one memory holds for all of them. We take as reference the memory $\mathbf{d}_{\text{ref}}$ in which every subspace has its first index active, and read it as a \emph{vacuum}: $r$ sites, all in the ground state. From here on we take $t_i = t$ for all $i$.

\subsection{Defects}
\label{app:defectcount}

Any other valid memory disagrees with the vacuum at some sites. We call each disagreement a \emph{defect}, and call its \emph{flavour} the choice of which of the $t-1$ non-reference values $k \in \{2,\dots,t\}$ the site took. A memory is then specified by which sites carry defects and what flavour each one has, and its distance from the reference is the number of defects $u$. We denote the set of memories with $u$ defects, the \emph{shell}, by $U_u$, and the set within distance $b$, the \emph{ball}, by $B_b$:
\begin{equation}
  |U_u| = S_u = \underbrace{\binom{r}{u}}_{\text{which sites}}
        \underbrace{(t-1)^u}_{\text{which flavours}},
  \qquad
  |B_b| = \sum_{u=0}^{b} S_u .
  \label{eq:shell}
\end{equation}
At $t = 2$ there is one flavour, and a defect is just a flipped site; for $t > 2$ flavour is an internal degree of freedom. Since flavours may be relabelled site by site and sites permuted freely, any $u$-defect configuration can be carried to any other, so every memory in $U_u$ is equivalent to every other.

\subsection{Shell decomposition under site permutations}
\label{app:multiset}

We define the operation $R_{i,k}$ that changes the active index of subspace $i$ from $1$ to $k \neq 1$, i.e. places a defect of flavour $k$ at site $i$, and let $P \in S_r$ permute the subspaces. The \emph{flavour content} of a memory in $U_u$ is the multiset of its defect flavours, which we write as occupation numbers $\mathbf{n} = (n_2, \dots, n_t)$, with $n_k$ the number of defects of flavour $k$ and $\sum_k n_k = u$. Site permutations preserve the flavour content, so each content labels a set of memories closed under $S_r$.

\begin{proposition}
\label{prop:orbits}
$U_u$ is the disjoint union of $S_r$-orbits, one for each flavour content $\mathbf{n}$,
\begin{equation}
  U_u = \coprod_{\mathbf{n}} \mathcal{O}_{\mathbf{n}}, \qquad
  \mathcal{O}_{\mathbf{n}} = \bigl\{ P\, R_{1,k_1} R_{2,k_2} \cdots R_{u,k_u}\, \mathbf{d}_{\text{ref}} : P \in S_r \bigr\},
\end{equation}
where $(k_1,\dots,k_u)$ is any ordering of the content $\mathbf{n}$, and
\begin{equation}
  |\mathcal{O}_{\mathbf{n}}| = \frac{r!}{(r-u)!\,\prod_{k} n_k!} .
\end{equation}
\end{proposition}

\begin{proof}
Every memory in $U_u$ is obtained by placing its defects on the first $u$ sites, in some order, and then permuting the sites, so the orbits cover $U_u$. Two memories with different contents cannot be related by a site permutation, so the orbits are disjoint. The stabilizer of a representative permutes the $r-u$ defect-free sites among themselves and the $n_k$ defects of each flavour among themselves, so $|\text{Stab}| = (r-u)!\prod_k n_k!$, and the orbit-stabilizer theorem gives $|\mathcal{O}_{\mathbf{n}}|$.
\end{proof}

Summing over contents with the multinomial theorem recovers \eqref{eq:shell},
\begin{equation}
  \sum_{\mathbf{n}} \frac{r!}{(r-u)!\,\prod_k n_k!}
  = \binom{r}{u} \sum_{\mathbf{n}} \frac{u!}{\prod_k n_k!}
  = \binom{r}{u}(t-1)^u .
\end{equation}

\subsection{Twisted translation}
\label{app:twisted}

Two operations preserve $u$. Let $\phi_i$ advance the flavour at site $i$ cyclically through $\{2,\dots,t\}$, leaving the reference value fixed, and let $\Sigma$ translate all sites by one, as on a periodic chain. Their composition
\begin{equation}
  g = \Sigma\,\phi_1
  \label{eq:twist}
\end{equation}
translates the chain while advancing the flavour of whatever passes through a single marked bond, i.e. a twisted boundary condition. After $r$ steps every site has passed the bond once, so $g^r$ advances every defect's flavour by one; since flavours cycle with period $t-1$,
\begin{equation}
  |g| = r(t-1) \equiv L .
  \label{eq:gorder}
\end{equation}
For example, with $r = 3$, $t = 3$, $u = 1$, and $a,b$ the two flavours,
\begin{equation}
  a11 \to 1b1 \to 11b \to b11 \to 1a1 \to 11a \to a11 ,
\end{equation}
a single orbit of length $6$ that covers the shell exactly once, since $S_1 = r(t-1) = 6$.

\subsection{The cylinder}
\label{app:cylinder}

The orbits of $g$ partition each shell, and every orbit length divides $L$. Where $g$ acts freely, shell $u$ splits into
\begin{equation}
  N_u = \frac{S_u}{L} = \frac{1}{u}\binom{r-1}{u-1}(t-1)^{u-1}
  \label{eq:rings}
\end{equation}
rings of the same circumference $L$, independent of $u$. The space of valid memories is then a cylinder: a circle $\theta \in \mathbb{Z}_L$, the same at every radius, and a radial coordinate $u$ carrying multiplicity $N_u \propto S_u$.

Note $g$ can generate orbits shorter than $L$. This occurs in the presence of additional symmetry, for example, defect patterns that are periodic along the chain lie on shorter orbits, e.g.\ $(1,2,1,3,1,2)$ with $r=6$, $t=3$ has orbit length $4$ rather than $12$. We directly enumerate these orbits and find they hold a small fraction of each shell, which decreases with $r$, so the cylinder picture holds up to a correction that vanishes at large $r$.

\section{Recall and basins}
\label{app:basins}

\subsection{Capacity}
\label{app:capacity}

\begin{theorem}[Capacity]
\label{thm:capacity}
Let the rows of $\mathbf{D}$ be distinct valid memories. Then every stored memory is recalled exactly: $\mathcal{D}(\mathbf{d}_\mu) = \mathbf{d}_\mu$ for all $\mu$. In particular this holds when all $|\mathcal{M}| = \prod_{i=1}^r t_i$ valid memories are stored.
\end{theorem}

\begin{proof}
Let $\mathbf{i} = \mathbf{d}_\mu$. By \eqref{eq:self_dot}, $\mathbf{d}_\mu \cdot \mathbf{i} = r$, the maximum possible score. Any other row $\mathbf{d}_\nu \neq \mathbf{d}_\mu$ differs from $\mathbf{i}$ in at least one subspace, so by \eqref{eq:general_dot} $\mathbf{d}_\nu \cdot \mathbf{i} \le r - 1$. Hence $W = \{\mu\}$, and \cref{thm:fixedpoint} gives $\mathcal{D}(\mathbf{i}) = \mathbf{1}_{\supp(\mathbf{d}_\mu)} = \mathbf{d}_\mu$.
\end{proof}

\subsection{Basin radius}
\label{app:basin}

Apply a stored memory $\mathbf{d}_\mu$ to the network, and let
\begin{equation}
  s_\mu \equiv \max_{\nu \neq \mu} \mathbf{d}_\mu \cdot \mathbf{d}_\nu
\end{equation}
be the second-largest entry of the resulting overlap vector, i.e.\ the overlap of $\mathbf{d}_\mu$ with its closest competitor. Its distance to that competitor is $r - s_\mu$.

\begin{theorem}[Basin radius]
\label{thm:basin-lower}
Every valid query $\mathbf{i} \in \mathcal{M}$ that differs from $\mathbf{d}_\mu$ in
\begin{equation}
  u \;\le\; b_\mu \equiv \left\lfloor \frac{r - s_\mu - 1}{2} \right\rfloor
\end{equation}
subspaces is recalled as $\mathbf{d}_\mu$, i.e.\ $\mathcal{D}(\mathbf{i}) = \mathbf{d}_\mu$. The bound is tight: some query at distance $b_\mu + 1$ is not recalled as $\mathbf{d}_\mu$ alone.
\end{theorem}

\begin{proof}
Suppose $\mathbf{i}$ differs from $\mathbf{d}_\mu$ in $u$ subspaces. Each such change strictly removes one match with $\mathbf{d}_\mu$, so
\begin{equation}
  \mathbf{i} \cdot \mathbf{d}_\mu = r - u .
\end{equation}
For any other memory $\mathbf{d}_\nu$, each changed subspace can add at most one match, so
\begin{equation}
  \mathbf{i} \cdot \mathbf{d}_\nu \le \mathbf{d}_\mu \cdot \mathbf{d}_\nu + u \le s_\mu + u .
\end{equation}
$\mathbf{d}_\mu$ is the unique winner as long as
\begin{equation}
  r - u > s_\mu + u
  \quad\Longleftrightarrow\quad
  u < \frac{r - s_\mu}{2} ,
  \label{eq:basin-cond}
\end{equation}
and by \cref{thm:fixedpoint} the output is then $\mathbf{d}_\mu$. The largest integer satisfying \eqref{eq:basin-cond} is $b_\mu$. For tightness, let $\mathbf{d}_l$ attain $s_\mu$ and change $\mathbf{i}$ toward $\mathbf{d}_l$ on $b_\mu + 1$ of the subspaces where they differ. Then $\mathbf{i}\cdot\mathbf{d}_l = s_\mu + b_\mu + 1 \ge r - (b_\mu+1) = \mathbf{i}\cdot\mathbf{d}_\mu$, so $\mathbf{d}_\mu$ is no longer the unique winner.
\end{proof}

When $r - s_\mu$ is even, the boundary $u = (r - s_\mu)/2$ is an exact tie between $\mathbf{d}_\mu$ and $\mathbf{d}_l$. By \cref{thm:fixedpoint} the output is then their union, which contains $\mathbf{d}_\mu$ but is not equal to it: at the edge of the basin the DAN returns both candidates rather than choosing one. The radius $b_\mu$ is the unique-decoding radius $\lfloor (d_{\min}-1)/2 \rfloor$ of a code with minimum distance $d_{\min} = r - s_\mu$ \cite{MacWilliamsSloane1977}.

\subsection{Random memories}
\label{app:random}

Store $N_m$ memories drawn independently and uniformly from $\mathcal{M}$, with $t_i = t$. By the homogeneity of \cref{app:defectcount}, the distance between two independent draws has the shell distribution, so two draws lie within distance $1 \le u \le b$ of each other with probability
\begin{equation}
  p_b = \frac{|B_b| - 1}{t^r} = \frac{1}{t^r}\sum_{u=1}^{b} \binom{r}{u}(t-1)^u .
  \label{eq:pb}
\end{equation}

\begin{theorem}[Random memories]
\label{thm:basin-random}
For $p_b \ll 1$, the number of random memories that can be stored before two of them are expected to lie within distance $b$ of each other is
\begin{equation}
  N_m \approx \sqrt{\frac{2}{p_b}} = \sqrt{\frac{2\,t^r}{\sum_{u=1}^{b} \binom{r}{u}(t-1)^u}}
  \;\;\xrightarrow{\;t \gg 1\;}\;\;
  \sqrt{\frac{2\,t^r\, b!\,(r-b)!}{r!\,(t-1)^b}} .
\end{equation}
\end{theorem}

\begin{proof}
There are $\binom{N_m}{2}$ pairs of stored memories, and each pair lies within distance $b$ with probability $p_b$, so the expected number of such pairs is
\begin{equation}
  \lambda = \binom{N_m}{2}\, p_b \approx \frac{N_m^2}{2}\, p_b .
\end{equation}
For $p_b \ll 1$ the number of close pairs is approximately Poisson with mean $\lambda$, so the first close pair is expected at $\lambda \sim 1$, i.e.\ $N_m \approx \sqrt{2/p_b}$. For large $t$ the sum in \eqref{eq:pb} is dominated by its largest term, $u = b$, since $(t-1)^b \gg (t-1)^{b-1}$, which gives the second form.
\end{proof}

\section{Stability \& Energy Formulation}

\subsection{Motivating the scalar energy}
\label{energymoti}

Following \cite{Kozachkov}, a neuron maps its input $i$ to its state $s = f(i)$. Notice that this has the form of the relation between conjugate momentum \& generalized velocity, $p = \partial\mathcal L/\partial\dot q$, with $s$ as momentum \& $i$ as velocity. The neuron's Lagrangian is therefore
\begin{equation}
  \mathcal L(i) = \int f(i)\,di , \qquad s = \frac{\partial\mathcal L}{\partial i},
\end{equation}
\& its Legendre transform gives the energy as a function of the state,
\begin{equation}
  E(s) = s\,i - \mathcal L(i), \qquad \frac{\partial E}{\partial s} = i .
\end{equation}
The transform exists \& is invertible when $f$ is monotone, i.e.\ $\mathcal L$ is convex. Adding the interactions between neurons to $E$ gives the network energy used to study equilibria, stability \& convergence. 


\subsection{Two-layer derivation of the energy}
\label{Energyapp}

We take inspiration from \cite{Kozachkov} in deriving the energy formulation (brief motivation in \ref{energymoti}). We start with the update rule that models the DAN behavior in the $\beta \rightarrow \infty, \ \ y \rightarrow 0^+, \ \ \beta y \rightarrow \infty$

\begin{equation}
    \mathbf{v} \leftarrow \mathbf{D}^T \text{softmax}(\beta \mathbf{h} )
\end{equation}

\begin{equation}
    \mathbf{f} \leftarrow e^{-\frac{y}{\mathbf{v}}}
\end{equation}

The two layers have Lagrangians whose gradients give their activations,
\begin{equation}
  \frac{\partial\mathcal L_v}{\partial v_i} = e^{-y/v_i} = g_i , \qquad
  \frac{\partial\mathcal L_h}{\partial h_\mu} = \mathrm{softmax}(\beta\mathbf h)_\mu = f_\mu ,
\end{equation}
\begin{equation}
  \mathcal L_v = \sum_i \Bigl[v_i e^{-y/v_i} - y\,E_1\!\bigl(\tfrac{y}{v_i}\bigr)\Bigr] , \qquad
  \mathcal L_h = \frac1\beta \ln \sum_\mu e^{\beta h_\mu} ,
\end{equation}
where $E_1$ is the exponential integral, hence why we call it the "E1-MHN" in the main text. Taking the Legendre transform of each layer \& adding the interaction gives the two-layer energy \cite{KrotovHopfield2021}
\begin{equation}
  E = \mathbf v^{\mathsf T}\mathbf g - \mathcal L_v + \mathbf f^{\mathsf T}\mathbf h - \mathcal L_h - \mathbf f^{\mathsf T}\mathbf D\mathbf g ,
\end{equation}
whose gradients
\begin{equation}
  \frac{\partial E}{\partial \mathbf g} = \mathbf v - \mathbf D^{\mathsf T}\mathbf f , \qquad
  \frac{\partial E}{\partial \mathbf f} = \mathbf h - \mathbf D\mathbf g
\end{equation}
vanish at the fixed points of the updates. 

In order to derive our Eqn \ref{eq:energy-general}, which is an explicit function of ${\bf g}({\bf v})$ (\& not ${\bf f}({\bf h})$), we need to eliminate the dependence on ${\bf h}$. For fixed $\mathbf g$ the terms in $\mathbf f$ are convex, \& are minimized at $\mathbf h = \mathbf D\mathbf g$, i.e $\mathbf f = \mathrm{softmax}(\beta\mathbf D\mathbf g)$. Substituting, $\mathbf f^{\mathsf T}\mathbf h$ cancels the interaction, \& with $\mathbf v^{\mathsf T}\mathbf g - \mathcal L_v = \sum_i y\,E_1(y/v_i)$,
\begin{equation}
  E(\mathbf g) = \sum_i y\,E_1\!\Bigl(\frac{y}{v_i}\Bigr) - \frac1\beta \ln \sum_\mu e^{\beta\,\mathbf d_\mu\cdot\mathbf g}
  \equiv \sum_i \Psi(g_i) - \frac1\beta \ln Z .
\end{equation}
The first term is convex \& the second concave in $\mathbf g$, which is the split used by the CCCP updates of \cref{sec:e1} \cite{YuilleRangarajan2003}.

\subsubsection{Alternative: continuous-time derivation}
\label{app:continuous}

Alternatively, following {\it Krotov} \cite{KrotovHopfield2021,Kozachkov}, let the states evolve in time. Since $\mathbf g = \partial\mathcal L_v/\partial\mathbf v$, the chain rule gives
\begin{equation}
  \frac{dE}{dt} = \sum_i \frac{\partial E}{\partial g_i}\,\frac{dg_i}{dt}
  = \sum_{i,j} \frac{\partial E}{\partial g_i}\,\frac{\partial g_i}{\partial v_j}\,\frac{dv_j}{dt}
  = \sum_{i,j} \frac{\partial E}{\partial g_i}\,\frac{\partial^2\mathcal L_v}{\partial v_i\,\partial v_j}\,\frac{dv_j}{dt} ,
\end{equation}
\& likewise for the hidden layer with $\mathbf f = \partial\mathcal L_h/\partial\mathbf h$. We then demand
\begin{equation}
  \frac{\partial E}{\partial \mathbf g} = -\tau_v\,\dot{\mathbf v} , \qquad
  \frac{\partial E}{\partial \mathbf f} = -\tau_h\,\dot{\mathbf h} ,
\end{equation}
i.e.\ $\tau_v\dot{\mathbf v} = \mathbf D^{\mathsf T}\mathbf f - \mathbf v$ \& $\tau_h\dot{\mathbf h} = \mathbf D\mathbf g - \mathbf h$, so that
\begin{equation}
  \frac{dE}{dt} = -\tau_v\,\dot{\mathbf v}^{\mathsf T}\frac{\partial^2\mathcal L_v}{\partial\mathbf v^2}\,\dot{\mathbf v}
  - \tau_h\,\dot{\mathbf h}^{\mathsf T}\frac{\partial^2\mathcal L_h}{\partial\mathbf h^2}\,\dot{\mathbf h} \le 0 ,
\end{equation}
which holds so long as both Lagrangians are convex, i.e.\ their Hessians are positive semi-definite. Bounded energy \& $dE/dt \le 0$ then imply convergence to a fixed point, where both gradients vanish. In the fast hidden layer limit $\tau_h/\tau_v \ll 1$, the memory layer equilibriates first, so that
\begin{equation}
  \mathbf h = \mathbf D\mathbf g .
\end{equation}
Substituting this into the energy recovers $E(\mathbf g) = \sum_i y\,E_1(y/v_i) - \beta^{-1}\ln Z$, as above. The continuous flow \& the discrete CCCP updates of \cref{sec:e1} share the same energy \& fixed points, but differ in that Krotov's approach guarantees convergence only for infinitesimal time-steps $dt/\tau\rightarrow 0$. Whereas CCCP guarantees discrete energy-lowering updates \cite{YuilleRangarajan2003}, and hence is more practical for numerical simulation.

\subsection{DAN energy}

In the DAN limit of $\beta \rightarrow \infty, \ \ y\rightarrow 0^+, \ \ \beta y \rightarrow \infty$, the energy simplifies to

\begin{equation}
    E(x) = -\frac 1\beta \ln \sum_\mu e^{ (\beta Dg)_\mu}
\end{equation}

For $w$ winners with similarity score $o^*$ as $\beta \rightarrow \infty$, non-winning terms vanish

\begin{equation}
    E(x) = -\frac 1\beta \ln we^{ \beta o^*} = -o^* = -\max o^m
\end{equation}

\section{Analytical stationary point discussion}
\label{analyticalstatpoint}

For a continuous network, we assume that there exist a neighborhood $\mathcal{N}$ of states such that only $|W|$ memories influence convergence (ie are a part of the softmax) and others have negligible influence. We take a state $g \in \mathcal{N}$, and recall that the energy is

\begin{equation}
    E(\mathbf{g}) = \sum_i E(g_i) = \sum_i \psi(g_i) - \frac{1}{\beta}\ln Z(\mathbf{g}),
\end{equation}
where
\begin{equation}
    \psi'(g_i) = v(g_i) =  -\frac{y}{\ln g_i}
    \quad\Longrightarrow\quad
    \psi(g_i) = -y\,\mathrm{li}(g_i) = -y\,\mathrm{Ei}(\ln g_i), \qquad 0<g_i<1,
\end{equation}
and
\begin{equation}
    Z(\mathbf{g}) = e^{\beta \mathbf{D_1 g}} + e^{\beta \mathbf{D_2 g}} + ... + e^{\beta \mathbf{D_{|W|} g}}
\end{equation}
 
By the chain rule,
\begin{equation}
    \frac{d\ln Z}{dg_i}
    = \frac{Z'(\mathbf{g})}{Z(\mathbf{g})}
    = \beta\,\frac{\mathbf{D_1}e^{\beta \mathbf{D_1 g}} + \mathbf{D_2}e^{\beta \mathbf{D_2 g}} + ... + \mathbf{D_{|W|}}e^{\beta \mathbf{D_{|W|} g}}}{e^{\beta \mathbf{D_1 g}} + e^{\beta \mathbf{D_2 g}} + ... + e^{\beta \mathbf{D_{|W|} g}}}
    = \beta\, s(\mathbf{g}),
\end{equation}
where $s(\mathbf{g})$ is the softmax-weighted average of the memory entries,
\begin{equation}
    s(\mathbf{g}) = \mathbf{D_1} p_1 + \mathbf{D_2} p_2 + ... + \mathbf{D_{|W|}} p_{|W|}, \qquad
    p_{j} = \frac{e^{\beta \mathbf{D_j g}}}{Z(\mathbf{g})}, \qquad p_1 + p_2 + ... + p_{|W|} = 1 .
\end{equation}
Hence
\begin{equation}
    E'(\mathbf{g}) = v(\mathbf{g}) - s(\mathbf{g}) = -  \frac{y}{\ln \mathbf{g}} - s(\mathbf{g}).
\end{equation}

Setting $E'=0$ gives
\begin{equation}
    s(\mathbf{g}) = - \frac{y}{\ln \mathbf{g}}. \label{fixpoint}
\end{equation}

This is the stationary point condition for a given set of parameters.

We now express this in terms of individual coordinate directions and an arbitrary $g_i$. We can rewrite softmax as

\begin{equation}
    \text{softmax}(\beta \mathbf{Dg}) = \frac{e^{\beta \mathbf{d_j g}}}{\sum_k e^{\beta \mathbf{d_k}g}} = \frac{e^{\beta(D_{1j}g_1 + D_{2j}g_2 + ...+D_{nj}g_n)}}{\sum_k e^{\beta(D_{1k}g_1 + D_{2k}g_2 + ...+D_{nk}g_n)}}
\end{equation}

\begin{equation}
     =  \frac{A_je^{\beta D_{ij} g_i}}{\sum_{k \in W} A_k e^{\beta D_{ik}g_i}} , \ \ A_j \equiv \prod_{l \neq i} e^{\beta D_{lj}g_l}
\end{equation}

Which implies:

\begin{equation}
    s(\mathbf{g}) = \frac{\sum_j D_{ij}A_je^{\beta D_{ij}g_i}}{\sum_j A_je^{\beta D_{ij}g_i}}
\end{equation}

And the stationary point condition is now

\begin{equation}
    \frac{\sum_j D_{ij}A_je^{\beta D_{ij}g_i}}{\sum_j A_je^{\beta D_{ij}g_i}} = \frac{-y}{\ln g_i}
\end{equation}

    We denote

\begin{equation}
    A_+ \equiv \sum_{j:D_{ij}=1} A_j, \ \ \ \ A_- \equiv \sum_{j:D_{ij} =0} A_j
\end{equation}

Then

\begin{equation}
    \frac{A_+e^{\beta g_i}}{A_+e^{\beta g_i} + A_-}
\end{equation}

\begin{equation}
    \implies \frac{A_+e^{\beta g_i}}{A_+e^{\beta g_i} + A_-} = \frac{-y}{\ln g_i} \implies g_i = \exp[-y(1+\frac{A_-}{A_+e^{\beta g_i}})]
\end{equation}

Which depends on the specific memories and their relationship to the input in general, however is solvable for any given dataset. In the DAN limit $\beta \rightarrow \infty,y\rightarrow0, \beta y \rightarrow \infty$, we can ensure that the union of supports rule is maintained. Say that all $|W|$ memories are 0 on coordinate $i$. Then 

\begin{equation}
    A_+ = 0 \implies 0 = \frac{-y}{\ln g_i} \label{zeroi}
\end{equation}

This is satisfied for $g_i \rightarrow 0$ as desired, since all $i$ coordinates among winners being 0 should return 0, irrespective of the input. If at least one $i$th coordinate among the winners is 1, then $A_+$ is finite, and the stationary condition is

\begin{equation}
    \ln(g_i) = 0
\end{equation}

Which is satisfied for $g_i = 1$ as desired, since any one of the $i$th coordinates among the winners being active should result in the output along that coordinate being 1.

\medskip

To generalize for the stationary points of a whole vector, we must enforce that the slope along all directions must be 0. This happens when the following are all satisfied:

\begin{equation}
    \frac{\partial E}{\partial g_1} = 0, \ \ \frac{\partial E}{\partial g_2} = 0, \ \ ... \ \ , \frac{\partial E}{\partial g_n} = 0
\end{equation}

Which implies that, for all $i$

\begin{equation}
    g_i = \exp[-y(1+\frac{A_-}{A_+e^{\beta g_i}})].
\end{equation}

These must hold simultaneously for the corresponding $(g_1, g_2, ..., g_n)$ to be a fixed point, and an analysis of the hessian at the fixed points would determine stability conditions per direction at each fixed point.

While the search for solutions to this system of highly coupled equations is in general difficult, the system can be considerably simplified if we assume that 1: only the winners contribute to the softmax, and 2: that a large portion of their coordinates are the same across all winners. In the large $\beta$ limit and for structured data, these are reasonable assumptions to make. We denote $I$ as the set of indices whose values are equal among all the winners, and we first analyze the case of $i\in I$, where we see from \ref{zeroi} if all of the values are 0:

\begin{equation}
    0 = -\frac{y}{\ln{g_i}}
\end{equation}

    Which we saw implies that the stationary point is at $x \rightarrow 0$ and is a minimum of the coordinate for any finite $y$. Similarly, if all values of $i$ are 1, $w = |W|$, and we ge that:

\begin{equation}
    g_i = \exp(-y)
\end{equation}

    Which is again constant for the coordinate, irrespective of the other coordinates. This tells us that the fixed points in these directions are not dependent on the dataset or the input. For the case of $i \notin I$:
    
\begin{equation}
    \frac{\sum_j D_{ij}A_jA^\prime_je^{\beta D_{ij}g_i}}{\sum_j A_jA^\prime_je^{\beta D_{ij}g_i}} = \frac{-y}{\ln g_i} \label{newenergy}
\end{equation}

    Where

\begin{equation}
    A_j^\prime \equiv \prod_{l \in I} e^{\beta D_{lj}g_l}, \ \ A_j \equiv \prod_{l \notin I \setminus i} e^{\beta D_{lj}g_l} 
\end{equation}
    
    Since coordinates among the winners in $I$ are equal, $A_j^\prime$ are equal in all terms of \ref{newenergy}, so the expression simplifies to:

\begin{equation}
    \frac{\sum_j D_{ij}A_je^{\beta D_{ij}g_i}}{\sum_j A_je^{\beta D_{ij}g_i}} = \frac{-y}{\ln g_i}
\end{equation}

    We denote

\begin{equation}
    A_+ \equiv \sum_{j:D_{ij}=1} A_j, \ \ \ \ A_- \equiv \sum_{j:D_{ij} =0} A_j
\end{equation}

Then

\begin{equation}
    \frac{A_+e^{\beta g_i}}{A_+e^{\beta g_i} + A_-}
\end{equation}

\begin{equation}
    \implies \frac{A_+e^{\beta g_i}}{A_+e^{\beta g_i} + A_-} = \frac{-y}{\ln g_i} \implies g_i = \exp[-y(1+\frac{A_-}{A_+e^{\beta g_i}})]
\end{equation}

Yielding a similar expression as before, however this time the stationary condition for $i \notin I$ is only dependent on the other indices $\notin I$, and there are only $|\neg I|$ coupled equations, since the other indices in $I$ have stationary points that don't depend on other coordinates. 

\medskip

We can analyze some consequences of this. For the continuous MHN case with $|W|=2, \ \  |\mathbf{D_a}|^2 = |\mathbf{D_b}|^2$, $\psi(\mathbf{g}) = \frac 12 \mathbf{g}^2$, so the stationary point condition reduces to

\begin{equation}
    \mathbf{g} = s(\mathbf{g}) = \mathbf{D_a} p_a + \mathbf{D_b} p_b
\end{equation}

The case of $D_{ia} = D_{ib}$ is addressed above, so for the case of mismatched coordinates, we can see that any input $\mathbf{g}$ equidistant from $\mathbf{D_a}$ and $\mathbf{D_b}$ ensures that $p_a = p_b = \frac 12$, resulting in

\begin{equation}
    s(\mathbf{g}) = \frac 12\mathbf{D_a} + \frac 12 \mathbf{D_b} = \mathbf{g}
\end{equation}

For the DAN case, $\psi^\prime(\mathbf{g}) = -\frac{y}{\ln \mathbf{g}}$, so the same procedure does not necessarily hold. That being said, $s(\mathbf{g})$ will always result in some linear combination of $\mathbf{D_a}$ and $\mathbf{D_b}$ so we can denote a new input as $\mathbf{c}(\mathbf{D_a}+\mathbf{D_b})$, where $\mathbf{c}$ is a componentwise scaling factor on the linear combination $\mathbf{D_a} + \mathbf{D_b}$ to be solved for. Then the stationary point condition is

\begin{equation}
    \frac{-y}{\ln \mathbf{c}(\mathbf{D_a}+\mathbf{D_b})} = s \left[ \mathbf{c}(\mathbf{D_a}+\mathbf{D_a})) \right] = \frac 12 (\mathbf{D_a}+\mathbf{D_b})
\end{equation}

Since $|\mathbf{D_a}| = |\mathbf{D_b}|$ and $p_a = p_b$.\footnote{This is true only for the one-hot constraint of the DAN latent space. For continuous memories the simplification $s \left[ \mathbf{c}(\mathbf{D_a}+\mathbf{D_a})) \right] = \frac 12 (\mathbf{D_a}+\mathbf{D_b})$ does not hold in general, even for memories of equal norm} We then solve for $\mathbf{c}$ to get the following componentwise expression for the scaling factor necessary to make $\mathbf{c}(\mathbf{D_a}+\mathbf{D_b})$ a stationary point

\begin{equation}
    c_i = \frac{e^{\frac{-2y}{D_{ai} + D_{bi}}}}{D_{ai} + D_{bi}}
\end{equation}

At the mean between $\mathbf{D_a}$ and $\mathbf{D_b}$, $c_i = \frac 12\, \forall i$ and $D_{ai} + D_{bi} = 1$ for mismatched coordinates at $i$

\begin{equation}
    \frac 12 = e^{-2y} \implies y = \frac{\ln 2}{2}
\end{equation}

So, for $i$ such that the mean along that component is $\frac 12$, a value of $y = \frac{\ln 2}{2}$ would result in the mean being stationary. For the case of $|W| = w$:

\begin{equation}
    \frac{-y}{\ln \mathbf{c}(\mathbf{D_a}+\mathbf{D_b}+...+\mathbf{D_w})} = s\left[\mathbf{c}(\mathbf{D_a}+\mathbf{D_b}+...+\mathbf{D_w})\right]
\end{equation}

    Expanding $s\left[\mathbf{c}(\mathbf{D_a}+\mathbf{D_b}+...+\mathbf{D_w})\right]$ shows that, in order for the 2-winner simplification of $s\left[\mathbf{c}(\mathbf{D_a}+\mathbf{D_b}+...+\mathbf{D_w})\right]$ to extend to the general case, the following must be satisfied

\begin{equation}
    \mathbf{D^T_i}\mathbf{D} = \mathbf{D^T_j}\mathbf{D} \ \ \forall i,j
\end{equation}

Or equivalently, that the winners make up the $n-1$ dimensional simplex around the input. If this is satisfied, then

\begin{equation}
    s\left[\mathbf{c}(\mathbf{D_a}+\mathbf{D_b}+...+\mathbf{D_w})\right] = \frac 1w (\mathbf{D_a}+\mathbf{D_b}+...+\mathbf{D_w})
\end{equation}

\begin{equation}
    \implies c_i = \frac{e^{\frac{-wy}{D_{ai} + D_{bi} + ... + D_{wi}}}}{D_{ai} + D_{bi} + ... + D_{wi}}
\end{equation}

\section{Analog offset model}
\label{app:offsets}

\subsection{Counts as gate voltages}
In subthreshold operation the drain current of a MOS transistor is exponential in its gate voltage, $I = I_0\, e^{\kappa V/U_T}$, where $U_T$ is the thermal voltage \& $\kappa$ the subthreshold slope factor \cite{Lazzaro1989, Elfadel1993}. We encode memory $\mu$'s count as the gate voltage of one WTA branch,
\begin{equation}
  V_\mu = V_0 + \Delta V\, o_\mu ,
\end{equation}
with a fixed step $\Delta V$ per count. All branches share a tail current $I_{\text{tot}}$, so each branch's share is
\begin{equation}
  p_\mu = \frac{I_\mu}{I_{\text{tot}}} = \frac{e^{\kappa V_\mu/U_T}}{\sum_\nu e^{\kappa V_\nu/U_T}}
  = \mathrm{softmax}\bigl(\beta_{\text{eff}}\, o_\mu\bigr), \qquad
  \beta_{\text{eff}} = \frac{\kappa\,\Delta V}{U_T} .
\end{equation}
Note that the common offset $V_0$ cancels, and the gain is set by the step $\Delta V$.

\subsection{Offsets in units of counts}
Fabrication leaves each branch with a random, time-invariant (i.e static) shift in its effective gate voltage, its input-referred offset $\delta V_\mu$. We take these to be independent, Gaussian, fixed per chip, and independent of the applied signal \cite{Kinget2005, PelgromTuinhoutVertregt1998},
\begin{equation}
  V_\mu = V_0 + \Delta V\, o_\mu + \delta V_\mu , \qquad \delta V_\mu \sim \mathcal N(0, \sigma_V^2) .
\end{equation}
Factoring out the step,
\begin{equation}
  V_\mu = V_0 + \Delta V\,\bigl(o_\mu + \epsilon_\mu\bigr), \qquad
  \epsilon_\mu = \frac{\delta V_\mu}{\Delta V} \sim \mathcal N(0, \sigma^2), \qquad
  \sigma = \frac{\sigma_V}{\Delta V} ,
\end{equation}
so that $p_\mu = \mathrm{softmax}\bigl(\beta_{\text{eff}}(o_\mu + \epsilon_\mu)\bigr)$, which is \eqref{eq:wta-softmax}. Note that $\sigma$ is the offset measured in counts, as opposed to measured in volts ($\sigma_V$ of Ref \cite{PelgromTuinhoutVertregt1998}). Retrieval is determined by offset relative to the voltage gap $\Delta V$ between a winner \& a near-miss, not its absolute size in volts.




\bibliographystyle{elsarticle-num}
\bibliography{main}
\end{document}